\documentclass[preprint]{IEEEtran}
\usepackage[T1]{fontenc}
\usepackage{amsmath,amssymb}
\usepackage{graphicx}
\usepackage{booktabs}
\usepackage{xcolor}
\usepackage{cite}
\usepackage{url}
\usepackage{longtable}
\usepackage{multirow}
\usepackage{array}
\usepackage[colorlinks=true,linkcolor=blue,citecolor=blue,urlcolor=blue]{hyperref}
\makeatletter
\def\LT@makecaption#1#2#3{\LT@mcol\LT@cols c{\hbox to\z@{\hss\parbox[t]\LTcapwidth{%
  \centering\footnotesize #1{#2\\}\textsc{#3}\endgraf\vskip 0.6\baselineskip}\hss}}}
\makeatother

\newcommand{\sys}{EpicCO}

\begin{document}

\title{EpicCO: Evolving Frontier Solvers for Combinatorial Optimization with LLM Agents}

\author{Ni Zhang, Kuan Xu, Zhiguang Cao
\thanks{Ni Zhang, Kuan Xu, and Zhiguang Cao are with the School of Computing and Information Systems, Singapore Management University, Singapore (Email: ni.zhang.2025@phdcs.smu.edu.sg).}
}

\markboth{}{\sys{}: Evolving Frontier Solvers for Combinatorial Optimization}

\maketitle

\begin{abstract}
Large language models (LLMs) have shown promise in designing heuristics for combinatorial optimization, but most
existing approaches focus on modifying individual functions within relatively simple solvers, where substantial
improvements are easier to achieve. Whether LLM agents can further improve state-of-the-art solvers refined by
experts over many years remains an open question. 
To this end, we formulate solver improvement as an evolutionary search over complete solver implementations. We propose \sys{}, a multi-agent framework in which one lead and two scout islands explore diverse source-code modifications, with migration integrating improvements into the lead solver and paired statistical tests guiding reliable selection.
We evaluate \sys{} on eight state-of-the-art solvers covering four classical
combinatorial optimization problems (capacitated vehicle routing, job-shop scheduling, two-dimensional bin
packing, and weighted vertex coloring) and four problems involving real-world or industrial data
(maximum-weight independent set, critical node detection, glass cutting, and last-mile routing). Experimental
results demonstrate that \sys{} consistently improves all eight solvers and achieves new state-of-the-art
results under comparable or smaller computational budgets. Specifically, it reduces the gap to the best-known solutions from
0.238\% to 0.089\% in vehicle routing, from 3.80\% to 1.51\% in weighted vertex coloring, from 0.305\% to
0.222\% in maximum-weight independent set, and from 41.09\% to 12.73\% in glass cutting. \sys{} also improves
job-shop scheduling and bin packing, achieves solutions that outperform the best published results in critical
node detection by 0.86\% on average, and attains a last-mile routing score of 0.02389, surpassing the challenge
winner and all subsequently published results. The source code is available at \url{https://github.com/ZHANG-NI/EpicCO}.
\end{abstract}


\section{Introduction}\label{sec:intro}
\IEEEPARstart{C}{ombinatorial} optimization plays a central role in applications such as vehicle routing, industrial cutting, and production scheduling. State-of-the-art (SOTA) solvers are typically developed through years of expert engineering, where even marginal improvements can yield substantial benefits at scale. Representative examples include hybrid genetic search for vehicle routing \cite{vidal2012hybrid,vidal2022hybrid}, tabu search with pattern mining for job-shop scheduling \cite{li2026combining}, and anytime tree search for industrial cutting \cite{libralesso2021anytime}. These solvers integrate sophisticated search operators, data structures, and control strategies that have been progressively refined over years of research, with further improvements on established benchmarks often measured in fractions of a percent.

Automating algorithm design and refinement has long been studied in evolutionary computation \cite{langdon2015optimizing,petke2018genetic}. Representative approaches include hyper-heuristics, which search for effective heuristic strategies \cite{burke2010genetic,branke2016automated,zhang2024survey}, and automatic algorithm configuration, which optimizes the parameter settings of existing solvers \cite{bezerra2016automatic}. Recent advances in large language models (LLMs) have extended automated algorithm design to program-level search \cite{wu2025evolutionary,sobania2025comparison}. Representative approaches evolve heuristic functions within fixed algorithmic templates, using LLMs to generate candidate programs and automated evaluations to guide selection \cite{romera2024mathematical,liu2024evolution,ye2024reevo,vanstein2025llamea,zhu2026simpleevol}. Although these methods achieve substantial improvements, their performance often remains below SOTA solvers. Other studies employ LLMs to generate complete solvers from problem descriptions \cite{jiang2025droc,zhang2026agentic,xu2026dream} or directly produce solutions \cite{jiang2025large}, but have yet to match the performance of specialized solvers on standard benchmarks.

Whether LLM agents can further improve mature, state-of-the-art solvers remains largely unexplored, and two
challenges stand in the way. First, these solvers comprise thousands of lines of highly optimized code, with
opportunities for improvement distributed throughout the program rather than confined to individual functions,
so the search must explore the whole program broadly. Second, potential improvements may be smaller than the
variation between independent runs, so an apparent gain may be noise and modifications must be selected by
reliable evaluation.

To address these challenges, we propose \sys{}, a multi-agent evolutionary framework that improves state-of-the-art solvers through full source-code evolution (Fig.~\ref{fig:framework}). Building on the island model of evolutionary computation \cite{alba2002parallelism}, \sys{} treats complete solver implementations as individuals and employs LLM agents as variation operators, enabling exploration beyond predefined heuristic components. To explore this large search space effectively, one lead and two scout islands pursue different directions in parallel, while a shared board helps reduce redundant exploration. Modifications discovered by scouts are migrated to the lead island for further evaluation, allowing improvements from different directions to be combined, while periodic resynchronization enables scouts to build on the lead's latest accepted version. To distinguish genuine improvements from run-to-run variability, an independent judge evaluates candidates against their accepted versions using paired runs on identical development instances and random seeds, with a two-stage statistical test guiding selection.

We evaluate \sys{} on eight open-source solvers with reported state-of-the-art performance, covering four classical combinatorial optimization problems (capacitated vehicle routing, job-shop scheduling, two-dimensional guillotine bin packing, and weighted vertex coloring) and four problems involving industrial or real-world data (maximum-weight independent set, critical node detection, glass cutting, and last-mile routing). The experiments show that \sys{} improves all eight solvers across 11 public benchmarks and establishes new state-of-the-art results under comparable or smaller computational budgets, at a median LLM cost of US\$57 per problem.

Our contributions are threefold:
\begin{itemize}
\item First, we formulate solver improvement as a search over complete solver
implementations. Given the source code of a published solver, the objective is to identify an improved version
that outperforms the original one.
\item Second, we propose \sys{}, an island model based evolutionary framework that makes full use of the exploration ability of LLMs while keeping selection reliable. One lead and two scout agents explore solver modifications in parallel and share the accepted ones, and paired statistical tests decide which modifications are kept.
\item Third, experiments show that \sys{} improves eight leading solvers across four classical
combinatorial optimization problems and four problems involving industrial or real-world data. The enhanced
solvers establish new state-of-the-art results at a low cost.
\end{itemize}

\section{Related Work}\label{sec:related}

\subsection{Specialized and Learned Solvers}
State-of-the-art performance in combinatorial optimization is largely achieved by specialized metaheuristics, including hybrid genetic search \cite{vidal2012hybrid,vidal2022hybrid} and adaptive iterated local search \cite{maximo2024ails} for vehicle routing, tabu search with path relinking or pattern mining for job-shop scheduling \cite{peng2015tabu,li2026combining}, ruin-and-recreate heuristics for bin packing \cite{gardeyn2022goal}, memetic search for critical node detection \cite{zhou2021variable,zhou2024detecting}, iterated local search for independent sets \cite{nogueira2018hybrid,grossmann2025concurrent}, and tree search for glass cutting \cite{libralesso2021anytime}. These solvers have been refined over years of algorithm engineering, with search operators, data structures, and control strategies carefully tailored to each problem. Recent neural approaches learn policies to construct or improve solutions \cite{zhang2025adversarial,zhang2025hybrid,zhang2026deg,zhang2020learning,zhang2024deep}, although specialized metaheuristics generally remain stronger on standard benchmarks.

\subsection{LLM-based Heuristic Evolution}
Recent studies have explored LLMs for automated heuristic design \cite{wu2025evolutionary,vanstein2025llamea,zhang2026llm}. FunSearch \cite{romera2024mathematical} combines program generation with evolutionary evaluation, EoH \cite{liu2024evolution} evolves heuristics through natural-language descriptions, and ReEvo \cite{ye2024reevo} incorporates reflection into the evolutionary process. These approaches typically optimize individual heuristic functions, such as priority rules or penalty updates, within fixed algorithmic templates. Their search spaces are therefore restricted to specific components, and performance is commonly evaluated against the original templates or basic heuristics. More closely related to our work, PyVRP$^{+}$ \cite{malik2026pyvrp}, AILS-AHD \cite{xie2026enhancing}, and LaF-MCTS \cite{guo2026automated} use LLMs to improve operators or components of competitive vehicle-routing solvers. These studies demonstrate the potential of LLM-guided algorithm improvement, while focusing on selected components of routing algorithms.

\subsection{LLM-based Solver Generation}
Another research direction uses LLMs to construct complete solvers or generate solutions directly. DRoC \cite{jiang2025droc} retrieves constraint-specific knowledge to generate solvers for complex routing problems, while AFL \cite{zhang2026agentic} coordinates multiple agents to generate solver code from problem instances. DRAGON \cite{chen2026dragon} employs LLM agents to decompose large-scale optimization problems and reconstruct solutions, whereas \cite{jiang2025large} investigates direct solution generation using LLMs. These methods emphasize flexibility across problem variants, but their solution quality generally remains below that of specialized state-of-the-art solvers.

\subsection{Positioning of \sys{}}
Unlike approaches that design individual heuristic components or generate solvers from scratch, \sys{} starts from existing state-of-the-art solvers and evolves their complete source code. It adopts an island-model evolutionary framework \cite{alba2002parallelism}, in which LLM agents propose modifications to complete solver implementations, paired statistical tests guide selection, and migration enables the exchange of accepted modifications.

\begin{figure*}[!t]
\centering
\includegraphics[width=0.97\textwidth]{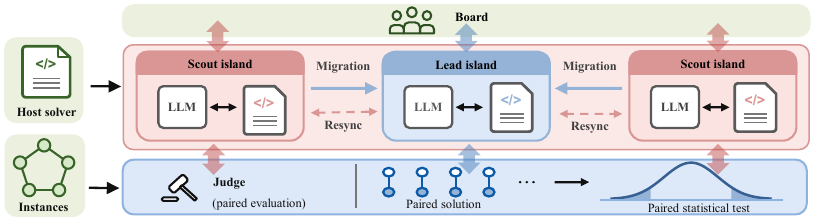}
\caption{Overview of \sys{}. Starting from the host solver $A_0$, one lead and two scout islands independently
explore modifications to the complete source code using LLM agents. A shared board records each island's current
search direction to encourage diverse exploration. For reliable selection, the judge evaluates each candidate
against the island's accepted version on the same development instances $\mathcal{D}$ and random seeds, accepting
modifications only when paired statistical tests confirm an improvement. Modifications accepted on scout islands are migrated to the lead island for further evaluation, while scouts periodically resynchronize with the lead's
latest accepted version. The final version of the lead island serves as the output of \sys{}.}
\label{fig:framework}
\end{figure*}

\section{Problem Formulation}\label{sec:problem}
A \emph{solver} $A$ for a combinatorial optimization problem is a program that returns a feasible solution for an
instance $x$ within a time limit $T$. Let $f(A,x,r)$ denote the objective value (smaller is better) obtained by
$A$ on $x$ with random seed $r$, and $\bar f(A,x)$ its mean over seeds. The \emph{host solver} $A_0$ is a published state-of-the-art solver, given as source code. \emph{Solver improvement} seeks a
program $A$, reached by editing the source code of $A_0$, that minimizes
\begin{equation}\label{eq:delta}
\Delta(A)=\frac{1}{|\mathcal{B}|}\sum_{x\in\mathcal{B}}\frac{\bar f(A,x)-\bar f(A_0,x)}{\bar f(A_0,x)}
\end{equation}
on the host's public benchmark $\mathcal{B}$ under the same time limit. The
search may run solvers only on development instances $\mathcal{D}$ with $\mathcal{D}\cap\mathcal{B}=\emptyset$;
$\mathcal{B}$ and every result on it remain unavailable until the search has ended.

Two key characteristics distinguish this setting from existing LLM-based heuristic design
\cite{romera2024mathematical,liu2024evolution}, which typically optimizes individual functions within fixed
algorithmic templates. First, the search space encompasses complete solver implementations, allowing
modifications to any part of the source code. Second, since $A_0$ is already state of the art, attainable
improvements $|\Delta|$ may be comparable to the solver's run-to-run variability, making reliable candidate
selection difficult with only a few evaluations.

\section{Methodology}\label{sec:method}
\sys{} searches for a solver $A$ that minimizes $\Delta(A)$ in Eq.~\eqref{eq:delta} while running solvers only on
$\mathcal{D}$ (Fig.~\ref{fig:framework}). It evolves solver versions on three islands, selects them with a paired
statistical test and couples the islands through migration, resynchronization and a board.

\subsection{Solver Evolution}

\sys{} evolves complete solver implementations, with each individual representing a version of the host solver. The framework maintains three islands, indexed by $k \in \{\ell,1,2\}$, comprising one lead island $\ell$ and two scout islands. Each island represents an independent evolutionary search process, maintaining its own accepted solver version $A^k$, search history $H_k$, and LLM agent $\pi_k$, which explores modifications along a distinct search direction. All islands are initialized with the host solver $A_0$.

At each iteration, agent $\pi_k$ examines the source code of $A^k$ and proposes a candidate by introducing a single modification:
\begin{equation}\label{eq:variation}
A' = \pi_k\bigl(A^k,H_k,\mathcal{M}\bigr),
\end{equation}
where $H_k$ records the island's previous experiments and $\mathcal{M}$ denotes the shared board (Section~\ref{sec:coord}). The agent can build and test its modifications on the development instances $\mathcal{D}$ before submitting the candidate for evaluation.

Each island follows an elitist selection strategy, retaining a candidate only when it satisfies the acceptance criterion:
\begin{equation}\label{eq:elitist}
A^k \leftarrow
\begin{cases}
A' & \text{if } \mathrm{acc}(A',A^k)=1,\\
A^k & \text{otherwise}.
\end{cases}
\end{equation}
Here, the LLM agent serves as the variation operator, while the acceptance rule $\mathrm{acc}$, detailed in the following subsection, determines selection. All experiments are conducted in a sandbox environment where agents have no internet access or access to external resources, relying exclusively on the solver's source code and the results of their own experiments.

\subsection{Statistical Selection}

The performance gain from a single modification to a state-of-the-art solver is often smaller than its run-to-run variability, making it difficult to distinguish genuine improvements from random fluctuations based on only a few evaluations \cite{jin2005evolutionary}. To ensure reliable selection, \sys{} employs an independent judge to evaluate candidate modifications. The judge compares each candidate $A'$ against the island's currently accepted version $A^k$ using paired evaluations on the development instances $\mathcal{D}$. Specifically, for a given seed set $R$, both versions are evaluated on the same instances using identical seeds. The relative performance difference on each instance is computed as
\begin{equation}\label{eq:paired}
d_x^{R}=\frac{1}{|R|}\sum_{r\in R}
\frac{f(A',x,r)-f(A^k,x,r)}{f(A^k,x,r)},
\quad x\in\mathcal{D}.
\end{equation}
This paired evaluation reduces variability in the comparison between solver versions. Let $\bar d^{R}$ and $s^{R}$ denote the mean and standard deviation of $d_x^{R}$ across the development instances, respectively. The corresponding test statistic is defined as
\begin{equation}\label{eq:t}
t^{R}=\frac{\bar d^{R}}{s^{R}/\sqrt{|\mathcal{D}|}}.
\end{equation}
The mean $\bar d^{R}$ measures the relative performance difference on the development set $\mathcal{D}$, analogous to the benchmark-level metric defined in Eq.~\eqref{eq:delta}.

To distinguish genuine improvements from random fluctuations, the judge adopts a two-stage selection procedure with independent seed sets $R_1$ and $R_2$ and thresholds $\tau_1>\tau_2>0$. A candidate is accepted according to
\begin{equation}\label{eq:accept}
\begin{aligned}
\mathrm{acc}(A',A^k)=1\iff{}&
t^{R_1}\le-\tau_1\ \ \text{or}\\
&\bigl(\bar d^{R_1}<0,\ \bar d^{R_2}<0,\
t^{R_1\cup R_2}\le-\tau_2\bigr).
\end{aligned}
\end{equation}
Candidates showing sufficient evidence of improvement are accepted after the first stage. If the first stage is inconclusive, the candidate is evaluated using a second set of independent seeds and accepted only if both stages show improvement and the pooled test statistic meets the second threshold. This procedure enables early acceptance of clear improvements while requiring additional evidence for smaller gains.

\subsection{Migration, Resynchronization, and the Board}\label{sec:coord}

Exploring the full source code of a mature solver requires searching across diverse algorithmic components. Although independent islands can explore different directions in parallel, their searches may overlap, and improvements discovered separately may remain confined to different solver versions. Building on the island model of evolutionary computation \cite{alba2002parallelism}, \sys{} coordinates one lead island and two scout islands through a shared board, migration, and resynchronization to promote diverse exploration and consolidate improvements.

To reduce redundant exploration, a shared board records the current search direction $m_k$ of each island. All agents access $\mathcal{M}=\{m_\ell,m_1,m_2\}$ when proposing modifications, allowing them to pursue directions distinct from those explored by other islands. To integrate improvements across islands, each modification accepted by a scout island $k\in\{1,2\}$ is migrated to the lead island. The lead agent adapts the modification to its current solver version $A^\ell$, producing a candidate $\widetilde{A}$, which is accepted only if $\mathrm{acc}(\widetilde{A},A^\ell)=1$. Thus, migrated modifications undergo the same statistical selection procedure as locally proposed candidates. To propagate the lead island's accumulated improvements, scouts periodically resynchronize with its latest accepted version at the beginning of each work session, setting $A^k\leftarrow A^\ell$ whenever the lead has been updated. Together, migration and resynchronization allow improvements discovered along different search directions to accumulate in the lead solver while enabling scouts to continue exploring from its updated version. At the end of the search, the lead island's accepted version $A^{\star}=A^\ell$ is returned as the enhanced solver.

\section{Experimental Setup}\label{sec:setup}

We evaluate \sys{} on eight open-source solvers reported to achieve state-of-the-art performance (Table~\ref{tab:main}). Four solvers address classical combinatorial optimization problems, including capacitated vehicle routing \cite{vidal2022hybrid}, job-shop scheduling \cite{li2026combining}, two-dimensional guillotine bin packing \cite{gardeyn2022goal}, and weighted vertex coloring \cite{grelier2025combining}. The remaining four address problems involving industrial or real-world data, including maximum-weight independent sets on vehicle-routing conflict graphs \cite{grossmann2025concurrent}, critical node detection in real networks \cite{zhou2024detecting}, industrial glass cutting \cite{libralesso2021anytime}, and last-mile routing \cite{cook2024constrained}. All experiments start from the original source code released by the solver authors and use their corresponding public benchmarks for final evaluation.

\subsection{Problems and Benchmarks}\label{sec:problems}

\begin{figure*}[!t]
\centering
\includegraphics[width=\textwidth]{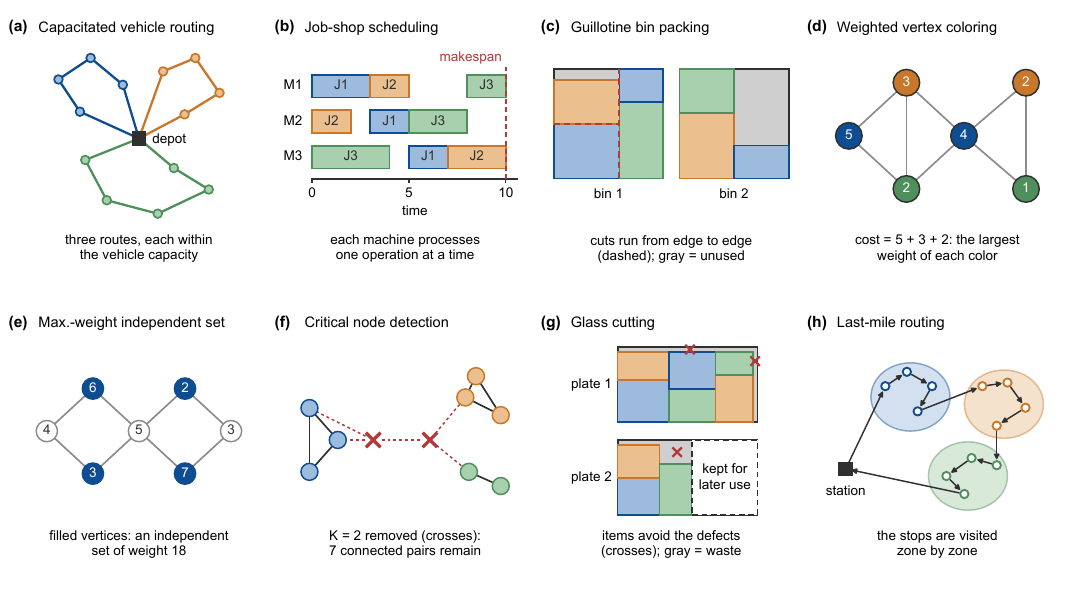}
\caption{Illustrative examples of the eight combinatorial optimization problems, where the example instances are independent of the benchmark instances.}
\label{fig:problems}
\end{figure*}

We consider eight combinatorial optimization problems, illustrated in Fig.~\ref{fig:problems}. For each problem, we describe its formulation, optimization objective, and public benchmark used for evaluation.

\textbf{Capacitated Vehicle Routing} (Fig.~\ref{fig:problems}a).
The capacitated vehicle routing problem (CVRP) considers a fleet of identical vehicles with capacity $Q$ serving $n$ customers from a common depot. Each customer $i$ has a demand $q_i$, and the distance between locations $i$ and $j$ is denoted by $d_{ij}$. The objective is to minimize the total travel distance by constructing a set of routes, each starting and ending at the depot, such that every customer is visited exactly once and the total demand on each route does not exceed $Q$. The number of routes is not fixed in advance. We use the X benchmark \cite{uchoa2017new}, which contains 100 instances with 100 to 1,000 customers and varies in depot locations, customer distributions, demand patterns, and customers per route. All distances are Euclidean and rounded to integers.

\textbf{Job-Shop Scheduling} (Fig.~\ref{fig:problems}b).
The job-shop scheduling problem (JSSP) consists of $n$ jobs processed on $m$ machines, where each job follows a predefined sequence of operations. Each operation requires a specific machine for a fixed processing time, and machines can process only one operation at a time. Operations must also respect their precedence constraints and cannot be interrupted. The objective is to determine a feasible schedule that minimizes the makespan, defined as the completion time of the last operation. We evaluate on two benchmarks comprising 80 Taillard instances \cite{taillard1993benchmarks} with 15 to 100 jobs on 15 or 20 machines, and 80 Demirkol et al.\ instances \cite{demirkol1998benchmarks} with 20 to 50 jobs on 15 or 20 machines. In half of the latter instances, machines are divided into two groups that each job visits sequentially.

\textbf{Two-Dimensional Guillotine Bin Packing} (Fig.~\ref{fig:problems}c).
This problem seeks to pack rectangular items into bins of one or several available sizes while minimizing the total area of bins used. Items cannot overlap or be rotated, and all cutting operations must satisfy guillotine constraints, meaning that each cut extends from one edge of a rectangular region to the opposite edge. Feasible layouts are constructed through recursive guillotine cuts, and the objective reduces to minimizing the number of bins when all bins have identical dimensions. We use the four benchmark suites from \cite{gardeyn2022goal}. The first contains 500 instances with 20 to 100 items and a single bin size \cite{berkey1987two,martello1998exact}, while the remaining three contain 500, 340, and 15 instances, respectively, with multiple bin sizes.

\textbf{Weighted Vertex Coloring} (Fig.~\ref{fig:problems}d).
Given an undirected graph with positive vertex weights $w_v$, the weighted vertex coloring problem assigns colors to vertices such that adjacent vertices receive different colors. Equivalently, the vertices are partitioned into independent sets $V_1,\ldots,V_k$, where the cost of each set is determined by its maximum vertex weight. The objective is to minimize $\sum_{i=1}^{k}\max_{v\in V_i}w_v$, with no prescribed number of colors. This formulation arises in batch scheduling, where conflicting jobs cannot be processed together and each batch requires the processing time of its longest job. The example in Fig.~\ref{fig:problems}d has three colors with a total cost of $5+3+2$. Our benchmark consists of 48 hard instances from the host solver's repository, with graph sizes ranging from approximately one hundred to several thousand vertices.

\textbf{Maximum-Weight Independent Set} (Fig.~\ref{fig:problems}e).
The maximum-weight independent set (MWIS) problem seeks a subset of vertices in a weighted undirected graph that maximizes the sum of vertex weights while ensuring that no two selected vertices are adjacent. We consider conflict graphs derived from vehicle routing \cite{dong2021new}, where each vertex represents a candidate route with an associated weight, and an edge connects two routes that cannot be selected simultaneously. Solving the MWIS problem therefore identifies the maximum-weight collection of mutually compatible routes. The benchmark contains 38 graphs divided equally into two groups of smaller and larger instances.

\textbf{Critical Node Detection} (Fig.~\ref{fig:problems}f).
The critical node detection problem (CNDP) aims to identify $K$ vertices whose removal minimizes the connectivity of the remaining graph. Connectivity is measured by the number of vertex pairs connected by a path, expressed as $\sum_C |C|(|C|-1)/2$, where $C$ denotes a connected component after vertex removal. In the example shown in Fig.~\ref{fig:problems}f, removing two vertices produces components of sizes three, three, and two, yielding $3+3+1=7$ connected pairs. This problem has applications in epidemic containment and communication network protection. The benchmark comprises 42 graphs, including 16 synthetic instances generated from four random graph models \cite{ventresca2012global} and 26 real-world networks.

\textbf{Glass Cutting} (Fig.~\ref{fig:problems}g).
The industrial glass-cutting problem involves cutting rectangular items from $6000\times3210$ mm glass plates under guillotine cutting, stacking, and defect constraints. Plates are processed in a fixed sequence, with cuts restricted to at most three stages, one additional trimming cut, and prescribed bounds on distances between cuts. Items are organized into stacks and must be produced in their specified order, while plate defects must be avoided by both items and cutting lines. The objective is to minimize glass waste, calculated as the total area of plates used minus the area of produced items and the reusable remainder beyond the final cut on the last plate. We use the industrial benchmark from the ROADEF/EURO Challenge \cite{roadef2018challenge,tlilane2018challenge}, comprising three sets of 20, 15, and 15 instances.

\textbf{Last-Mile Routing} (Fig.~\ref{fig:problems}h).
Last-mile routing seeks to determine delivery sequences that reflect the routing preferences of experienced drivers. Each route consists of a delivery station and typically more than one hundred stops, with information on packages, time windows, planning zones, and travel times between stops. Drivers often follow zone-based delivery patterns shaped by practical knowledge of roads, parking conditions, and customers, which may differ from the shortest-duration routes. The Amazon Last-Mile Routing Research Challenge \cite{merchan2024amazon,winkenbach2021technical} provides 6,112 historical routes and their observed stop sequences for learning these preferences. Predicted sequences are evaluated against the actual delivery order using a score that combines stop displacement with travel-time-weighted edit distance, where a score of zero indicates an exact match. The objective is to minimize the mean score across 3,052 evaluation routes.

\begin{table*}[!t]
\caption{Host solvers, public benchmarks, and results of the eight campaigns. $|\mathcal{B}|$ denotes the number of benchmark instances. Improvement is measured by $-\Delta(A^{\star})$ (Eq.~\eqref{eq:delta}), expressed as a percentage, with 95\% bootstrap confidence intervals. B/E/W indicates the number of instances on which the enhanced solver performs better than, equally to, or worse than the host solver. Cost denotes the LLM usage cost per campaign at published list prices.}
\label{tab:main}
\centering
\footnotesize
\setlength{\tabcolsep}{3pt}
\begin{tabular*}{\textwidth}{@{\extracolsep{\fill}}llllrrrr@{}}
\toprule
Problem & Host solver & Limit & Public benchmark & $|\mathcal{B}|$ & Improvement (\%) & B/E/W & Cost (\$) \\
\midrule
Vehicle routing & HGS-CVRP \cite{vidal2022hybrid} & $0.4n$ s & X set \cite{uchoa2017new} & 100 & 0.148 [0.109, 0.190] & 76 / 22 / 2 & 52 \\
Job-shop scheduling & HTSFP \cite{li2026combining} & 300 s & first set \cite{taillard1993benchmarks} & 80 & 0.158 [0.109, 0.210] & 38 / 42 / 0 & 67 \\
 & & & second set \cite{demirkol1998benchmarks} & 80 & 0.659 [0.505, 0.820] & 58 / 21 / 1 & \\
Bin packing (2D, guillotine) & GDRR \cite{gardeyn2022goal} & 60 s & suite 1 & 500 & 0.216 [0.065, 0.419] & 13 / 486 / 1 & 118 \\
 & & & suite 2 & 500 & 0.474 [0.412, 0.543] & 310 / 187 / 3 & \\
 & & & suites 3 and 4 & 355 & 1.11 [0.84, 1.41] & 202 / 140 / 13 & \\
Weighted vertex coloring & MCTS + RedLS \cite{grelier2025combining} & 300 s & hard instances & 48 & 2.01 [1.08, 3.30] & 40 / 8 / 0 & 46 \\
\midrule
Max.-weight independent set & CHILS \cite{grossmann2025concurrent} & 360 s & routing conflict graphs & 38 & 0.084 [0.060, 0.110] & 32 / 4 / 2 & 28 \\
Critical node detection & IRMS \cite{zhou2024detecting} & 300 s & real and synthetic networks & 42 & 7.16 [2.45, 13.1] & 22 / 16 / 4 & 32 \\
Glass cutting & MBA* \cite{libralesso2021anytime} & 180 s & challenge sets \cite{tlilane2018challenge} & 50 & 14.8 [12.0, 17.6] & 43 / 4 / 3 & 87 \\
Last-mile routing & Cook et al.\ \cite{cook2024constrained} & 240 s & evaluation routes \cite{merchan2024amazon} & 155 & 2.69 [1.39, 3.95] & 107 / 0 / 48 & 62 \\
\bottomrule
\end{tabular*}
\end{table*}

\newcommand{\vlab}[3]{\multirow{#1}{*}{\rotatebox[origin=c]{90}{\parbox{#2}{\centering #3}}}}
\newcommand{\lowerbetter}{$\downarrow$}
\newcommand{\higherbetter}{$\uparrow$}
\begin{table*}[p]
\renewcommand{\arraystretch}{1.62}
\caption{Comparison with reference methods across eight problems (lower is better). Results are percentage gaps to the best-known or best-published solutions, except for bin packing (total bins in the first benchmark suite) and last-mile routing (official score). Job-shop scheduling results are averaged over the instances of two benchmark sets. $\dagger$ denotes results obtained on our machine using one core; all other results are taken from published studies under the listed time limits. $\ast$ denotes the mean of published gaps across size ranges, weighted by the number of instances in each range. $\ddagger$ indicates that 29 of 30 instances were solved.}
\label{tab:baselines}
\centering
\footnotesize
\setlength{\tabcolsep}{0pt}
\setlength{\aboverulesep}{0pt}\setlength{\belowrulesep}{0pt}
\begin{tabular}{@{}c@{\hspace{7pt}}p{0.185\textwidth}p{0.128\textwidth}>{\centering\arraybackslash}p{0.105\textwidth}@{\hspace{10pt}}|@{\hspace{10pt}}c@{\hspace{7pt}}p{0.212\textwidth}p{0.162\textwidth}>{\centering\arraybackslash}p{0.072\textwidth}@{}}
\toprule
 & Method & Time & Result $\downarrow$ & & Method & Time & Result $\downarrow$ \\
\midrule
\vlab{14}{150pt}{\textbf{Vehicle routing}}
 & OR-Tools \cite{perron2025ortools} & $2.4n$ s & 4.01 & \vlab{14}{150pt}{\textbf{Last-mile routing}}
 & Challenge, 9th place \cite{amazon2021leaderboard} & as published & 0.0504 \\
 & LKH-3 \cite{helsgaun2017extension} & $2.4n$ s & 1.00 & & Challenge, 8th place \cite{amazon2021leaderboard} & as published & 0.0499 \\
 & PyVRP$^{\dagger}$ \cite{wouda2024pyvrp} & $0.4n$ s & 0.694 & & Challenge, 7th place \cite{amazon2021leaderboard} & as published & 0.0498 \\
 & ILS-SP \cite{subramanian2013hybrid} & $2.4n$ s & 0.66 & & Challenge, 6th place \cite{amazon2021leaderboard} & as published & 0.0485 \\
 & LaF-MCTS$^{\ast}$ \cite{guo2026automated} & $2.4n$ s & 0.55 & & Challenge, 5th place \cite{amazon2021leaderboard} & as published & 0.0484 \\
 & KGLS \cite{arnold2019knowledge} & $2.4n$ s & 0.53 & & Challenge, 4th place \cite{amazon2021leaderboard} & as published & 0.0436 \\
 & FILO2$^{\dagger}$ \cite{accorsi2024routing} & $0.4n$ s & 0.268 & & Mesa et al.\ \cite{mesa2023two} & as published & 0.0413 \\
 & HGS-CVRP$^{\dagger}$ \cite{vidal2022hybrid} & $0.4n$ s & 0.238 & & Challenge, 3rd place \cite{amazon2021leaderboard} & as published & 0.0391 \\
 & FILO \cite{accorsi2021fast} & $2.4n$ s & 0.20 & & Wu et al.\ \cite{wu2022learning} & as published & 0.0374 \\
 & VRPAgent \cite{hottung2026vrpagent} & $n$ s & 0.194 & & Challenge, 2nd place \cite{amazon2021leaderboard} & as published & 0.0353 \\
 & SISR \cite{christiaens2020slack} & $2.4n$ s & 0.19 & & Zattoni Scroccaro et al.\ \cite{zattoni2025inverse} & as published & 0.0302 \\
 & AILS-II$^{\dagger}$ \cite{maximo2024ails} & $0.4n$ s & 0.116 & & Cook et al.\ \cite{cook2024constrained} (1st place) & as published & 0.0248 \\
 & HGS-CVRP \cite{vidal2022hybrid} & $2.4n$ s & 0.11 & & Cook et al.$^{\dagger}$ \cite{cook2024constrained} & 240 s/batch & 0.02453 \\
 & \textbf{\sys{}} & $0.4n$ s & \textbf{0.089} & & \textbf{\sys{}} & 240 s/batch & \textbf{0.02389} \\
\midrule
\vlab{8}{112pt}{\textbf{Vertex coloring}}
 & MCTS + RedLS$^{\dagger}$ \cite{grelier2025combining} & 300 s & 3.80 & \vlab{8}{112pt}{\textbf{Critical nodes}}
 & CNA1 \cite{pullan2015heuristic} & 3,600 s & 20.00 \\
 & RedLS \cite{wang2020reduction} & 8 h & 2.95 & & IRMS$^{\dagger}$ \cite{zhou2024detecting} & 300 s & 16.39 \\
 & MCTS + UCB \cite{grelier2022monte} & 8 h & 2.72 & & IRMS \cite{zhou2024detecting} & 3,600 s & 12.72 \\
 & ILS-TS \cite{nogueira2021iterated} & 8 h & 2.65 & & MACNP \cite{zhou2019memetic} & 3,600 s & 11.18 \\
 & AHEAD \cite{grelier2024memetic} & 1 h & 2.13 & & VPMS \cite{zhou2021variable} & 3,600 s & 8.55 \\
 & HEAD + RedLS \cite{grelier2024memetic} & 4 h & 2.08 & & FastCNP \cite{zhou2017fast} & 3,600 s & 5.79 \\
 & AHEAD \cite{grelier2024memetic} & 4 h & 1.84 & & CPHS \cite{chen2024heuristic} & 3,600 s & 3.08 \\
 & \textbf{\sys{}} & 300 s & \textbf{1.51} & & \textbf{\sys{}} & 300 s & \textbf{$-$0.86} \\
\midrule
\vlab{7}{106pt}{\textbf{Bin packing}}
 & CHBP \cite{charalambous2011constructive} & as published & 7311 & \vlab{7}{106pt}{\textbf{Independent set}}
 & KaMIS, local search \cite{lamm2019exactly} & 360 s & 23.2 \\
 & ENH \cite{lodi2017partial,pietrobuoni2015two} & 60 s & 7289 & & Gurobi & 360 s & 3.55 \\
 & HHA \cite{hong2014hybrid} & 60 s & 7275 & & ILS-VND \cite{nogueira2018hybrid} & 360 s & 2.48 \\
 & GDRR$^{\dagger}$ \cite{gardeyn2022goal} & 60 s & 7240.3 & & METAMIS \cite{dong2025metaheuristic} & 360 s & 1.40 \\
 & HHTB \cite{cui2018applying} & as published & 7238 & & BSA \cite{haller2024bregman} & 360 s & 1.08 \\
 & PackingSolver$^{\dagger}$ \cite{fontan2020anytime} & 60 s & 7235.0 & & CHILS$^{\dagger}$ \cite{grossmann2025concurrent} & 360 s & 0.305 \\
 & \textbf{\sys{}} & 60 s & \textbf{7233.3} & & \textbf{\sys{}} & 360 s & \textbf{0.222} \\
\midrule
\vlab{7}{106pt}{\textbf{Job-shop scheduling}}
 & CP-SAT$^{\dagger}$ \cite{perron2025cpsat} & 300 s & 9.14 & \vlab{7}{106pt}{\textbf{Glass cutting}}
 & Challenge, 3rd place \cite{roadef2018challenge} & 180 s & 63.41 \\
 & BRKGA \cite{goncalves2014extended} & 1--5 h & 0.616 & & Challenge, 2nd place \cite{roadef2018challenge} & 180 s & 52.20 \\
 & TS/PR \cite{peng2015tabu} & 1--5 h & 0.496 & & MBA* \cite{libralesso2021anytime} (1st place) & 180 s & 45.43 \\
 & HTSFP$^{\dagger}$ \cite{li2026combining} & 1--5 h & 0.495 & & MBA*$^{\dagger}$ \cite{libralesso2021anytime}, one core & 180 s & 41.09 \\
 & HA \cite{xie2022hybrid} & 1--5 h & 0.316 & & MBA*$^{\dagger}$ \cite{libralesso2021anytime}, four cores & 180 s & 31.98 \\
 & HTSFP \cite{li2026combining} & 1--5 h & 0.277 & & PackingSolver$^{\dagger\ddagger}$ \cite{fontan2020anytime} & 180 s & 23.38 \\
 & \textbf{\sys{}} & 1--5 h & \textbf{0.225} & & \textbf{\sys{}} & 180 s & \textbf{12.73} \\
\bottomrule
\end{tabular}
\end{table*}

\subsection{Experimental Settings}\label{sec:settings}

\textbf{Campaign Settings.} All experiments use claude-opus-5-5 with three islands, each operating for 12 hours in sessions of at most two hours. Each campaign uses 10 development instances (18 for bin packing) and the same statistical selection parameters, with $|R_1|=|R_2|=4$, $\tau_1=1.7$, and $\tau_2=0.6$. Each island is allocated a computing job with 32 processor threads for evaluations, while the lead island receives an additional job.

\textbf{Development Instances.} To ensure independent evaluation, development instances are generated or selected separately from the public benchmark. Before each campaign, we verify that no benchmark instances are included in the development set, ensuring $\mathcal{D}\cap\mathcal{B}=\emptyset$. Neither the agents nor the judge can access $\mathcal{B}$ or its evaluation results.

\textbf{Final Evaluation.} The host solver $A_0$ and the enhanced solver $A^{\star}$ are executed in the same computing job, using one core and identical time limits ranging from 60 to 360 seconds. For vehicle routing, the time limit is $0.4n$ seconds, where $n$ is the number of customers. Each solver is evaluated with three random seeds per instance, except for the deterministic glass-cutting solver, which requires only one run. We first average the objective values across seeds for each instance and then compute the mean relative performance difference across benchmark instances according to Eq.~\eqref{eq:delta}. Statistical significance is assessed using a two-sided Wilcoxon signed-rank test, while 95\% confidence intervals are obtained from 20,000 bootstrap resamples of benchmark instances.

\textbf{Reference Methods.}
Table~\ref{tab:baselines} compares the enhanced solvers with existing methods across all eight problems. Results marked with $\dagger$ are obtained on our machine using a single core, while the remaining results are taken from published studies under the time limits reported in the table. For job-shop scheduling, we evaluate the host and enhanced solvers on the 50 and 80 instances used in the host paper, with time limits ranging from one to five hours. For glass cutting, we use the 30 instances from the challenge final. For a fair comparison, we recalculate the gaps of published methods against the latest best-known solutions.

\section{Experimental Results}\label{sec:results}
\subsection{Comparison with the Original SOTA Solvers and Baselines}
\textbf{Comparison With the Original SOTA Solvers.} Table~\ref{tab:main} summarizes the improvements achieved by \sys{} over the original state-of-the-art solvers. Under identical time limits, the enhanced solvers consistently outperform their original counterparts across all 11 public benchmarks ($P<0.001$ for each). Among 1,948 benchmark instances and route batches, \sys{} achieves better results on 941, identical results on 930, and worse results on only 77. The mean relative improvements are 0.148\% for vehicle routing, 0.158\% and 0.659\% for the two job-shop benchmarks, 0.22\% to 1.11\% for bin packing, and 2.01\% for vertex coloring. Improvements are also observed in maximum-weight independent set (0.084\%), critical node detection (7.16\%), glass cutting (14.8\%), and last-mile routing (2.69\%). Per-instance results are reported in Supplementary Section~S2.

\textbf{LLM Cost.}
As shown in Table~\ref{tab:main}, the LLM cost of a three-island campaign ranged from US\$28 to US\$118 across the eight problems, with a median of US\$57 per problem, based on published API pricing.

\textbf{Comparison With Other Baselines.} Beyond improving the original solvers, \sys{} establishes new state-of-the-art results across all eight problems (Table~\ref{tab:baselines}), outperforming the listed reference methods with comparable or lower computational budgets. In critical node detection, the mean gap to the best published solutions decreases from 16.39\% to $-0.86$\%, surpassing the previous best results on average. In glass cutting, the enhanced solver outperforms all challenge finalists on a single core, reducing glass waste by 15.5\% relative to the winning solver when evaluated on the same machine. Similarly, the enhanced job-shop solver surpasses the host's published results under the original evaluation settings.

\begin{figure}[!t]
\centering
\includegraphics[width=\columnwidth]{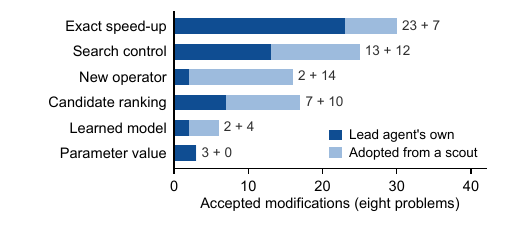}
\caption{The eight lead islands' 97 accepted modifications, by class and origin (the lead island's own + adopted
from a scout island's proposal).}
\label{fig:changes}
\end{figure}

\begin{figure}[!t]
\centering
\includegraphics[width=\columnwidth]{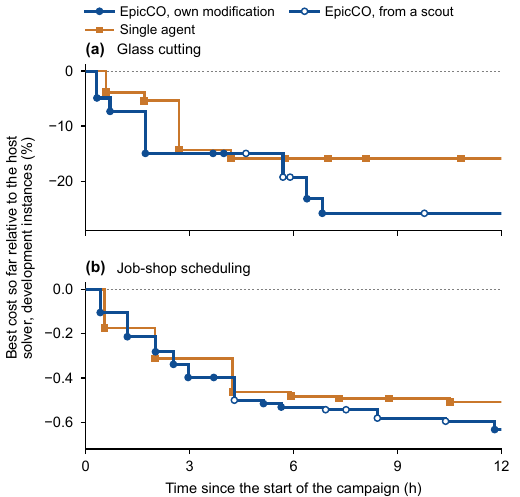}
\caption{Coordination ablation on the development instances of (a) glass cutting and (b) job-shop scheduling: the
lead island of one \sys{} campaign and a single agent without scouts, migration and board, each running for 12
hours. On the three single agents run per problem, the one with the best final value is shown. Markers indicate
accepted modifications; open markers indicate modifications adopted from a scout island. Curves show the best
value so far measured by the judge for the current version against the host solver (mean relative cost
difference over the 10 development instances, paired seeds).}
\label{fig:single}
\end{figure}

\begin{table}[!t]
\caption{Run-to-run variability of the host solver against the gain of one accepted modification on the four classical problems, in percent of the objective. Variability is the coefficient of variation of a single run over the seeds of the final test, averaged over the benchmark instances. Gain is the paired difference to the previous version measured by the judge.}
\label{tab:noise}
\centering
\footnotesize
\setlength{\tabcolsep}{3pt}
\begin{tabular*}{\columnwidth}{@{\extracolsep{\fill}}lrrr@{}}
\toprule
 & Variability & \multicolumn{2}{c}{Gain per modification} \\
\cmidrule(l){3-4}
Problem & of one run & Median [range] & Below variability \\
\midrule
Vehicle routing & 0.06 & 0.02 [0.01, 0.06] & 12 of 12 \\
Job-shop scheduling & 0.16 & 0.05 [0.01, 0.15] & 15 of 15 \\
Bin packing & 0.31 & 0.07 [0.00, 0.16] & 16 of 16 \\
Vertex coloring & 0.36 & 0.11 [0.05, 0.45] & 10 of 11 \\
\bottomrule
\end{tabular*}
\end{table}

\subsection{Analysis of Accepted Modifications}

\textbf{Modification Categories.}
\sys{} introduced modifications across a wide range of solver components. Across the eight campaigns, the lead islands accepted 97 modifications, ranging from 6 to 16 per problem (Fig.~\ref{fig:changes}). Two annotators independently classified these modifications into six categories using predefined criteria, agreeing on 95 of the 97 classifications. Exact speed-ups that preserved the solver's search decisions were the most common, with 30 modifications, followed by 25 in search control, 17 in candidate ranking or filtering, 16 involving new search operators, 6 introducing models learned from instance data, and 3 involving parameter adjustments. The complete list of accepted modifications for each solver is provided in Supplementary Section~S1.

\textbf{Improvement Magnitude and Variability.}
Individual improvements were often smaller than the solver's run-to-run variability. Across the eight campaigns, agents requested 1,073 paired evaluations, of which 585 candidates achieved lower mean objective values and 169 were accepted. On the four classical problems, the host solvers exhibited run-to-run variability of 0.06\% to 0.36\% of the objective, whereas the median improvement per accepted modification ranged from only 0.02\% to 0.11\% (Table~\ref{tab:noise}). Notably, 53 of the 54 accepted modifications on these problems yielded gains smaller than the variability of a single run, highlighting the importance of statistical selection.

\textbf{Migration and Island Contributions.}
Migration accounted for nearly half of the modifications accepted by the lead islands. Of the 71 modifications proposed by scouts, 47 were adopted, representing 47 of the 97 accepted modifications. The lead and scout islands also contributed different types of improvements. Scouts supplied 14 of the 16 new search operators, whereas the lead islands contributed 23 of the 30 exact speed-ups. These results suggest complementary roles in exploring new search strategies and refining existing implementations.

\textbf{Integration of Established Techniques.}
Many improvements resulted from incorporating established algorithmic techniques into existing solvers. Overall, 44 of the 97 accepted modifications employed known techniques, including guided local search and related removal in bin packing, ejection chains in vertex coloring, and Tarjan's algorithm in critical node detection. The modifications also varied across problems. In job-shop scheduling, 10 of the 15 modifications accelerated tabu search using techniques such as incremental topological ordering and Zobrist hashing. For maximum-weight independent set, 8 of 12 modifications adjusted search control, while all six modifications in last-mile routing introduced models learned from historical routes, including transition costs between delivery zones. In vehicle routing, the agents incorporated order crossover, selective route exchange, and edge assembly crossover, while also accelerating the solver's largest neighborhood. These findings demonstrate how LLM agents can improve mature solvers by identifying and integrating effective algorithmic techniques.

\subsection{Effect of Island Coordination}\label{sec:single}

To investigate the effectiveness of island coordination, we conduct an ablation study on three problems by comparing \sys{} with the best of three single-agent that removes the island coordination while retaining the same development instances and statistical selection procedure. For each problem, we perform three independent single-agent runs, each with a 12-hour time budget. As shown in Fig.~\ref{fig:single}, \sys{} generally achieves stronger and more consistent improvements on the development instances.

\section{Conclusion}\label{sec:conclusion}

This paper investigated the potential of LLM agents to further improve mature, state-of-the-art combinatorial optimization solvers. We formulated solver improvement as a search over complete solver implementations and proposed \sys{}, an island model based evolutionary framework that combines full source-code evolution, island coordination, and statistical selection. Experiments on eight state-of-the-art solvers, covering four classical problems and four problems involving industrial or real-world data, demonstrated consistent improvements and established new state-of-the-art results under comparable or smaller computational budgets, with a median LLM cost of US\$57 per problem. Analysis of the 97 accepted modifications revealed that individual gains on classical problems were often smaller than run-to-run variability, highlighting the importance of statistical selection. Furthermore, nearly half of the accepted modifications originated from scout islands, demonstrating their substantial contribution to solver evolution.


\bibliographystyle{IEEEtran}
\bibliography{refs}

@article{vidal2022hybrid,
  author        = {Vidal, Thibaut},
  title         = {Hybrid genetic search for the {CVRP}: Open-source implementation and {SWAP*} neighborhood},
  journal       = {Computers \& Operations Research},
  volume        = {140},
  pages         = {105643},
  year          = {2022},
  doi           = {10.1016/j.cor.2021.105643}
}

@article{li2026combining,
  author        = {Li, Mingjie and Hao, Jin-Kao and Wu, Qinghua},
  title         = {Combining hash-based Tabu search and frequent pattern mining for job-shop scheduling},
  journal       = {IISE Transactions},
  volume        = {58},
  number        = {6},
  pages         = {722--737},
  year          = {2026},
  doi           = {10.1080/24725854.2025.2532071}
}

@article{gardeyn2022goal,
  author        = {Gardeyn, Jeroen and Wauters, Tony},
  title         = {A goal-driven ruin and recreate heuristic for the {2D} variable-sized bin packing problem with guillotine constraints},
  journal       = {European Journal of Operational Research},
  volume        = {301},
  number        = {2},
  pages         = {432--444},
  year          = {2022},
  doi           = {10.1016/j.ejor.2021.11.031}
}

@article{grelier2025combining,
  author        = {Grelier, Cyril and Goudet, Olivier and Hao, Jin-Kao},
  title         = {Combining {Monte} {Carlo} Tree Search and Heuristic Search for Weighted Vertex Coloring},
  journal       = {SN Computer Science},
  volume        = {6},
  number        = {3},
  pages         = {283},
  year          = {2025},
  doi           = {10.1007/s42979-025-03811-x}
}

@article{grelier2022monte,
  author        = {Grelier, Cyril and Goudet, Olivier and Hao, Jin-Kao},
  title         = {On {Monte} {Carlo} Tree Search for Weighted Vertex Coloring},
  journal       = {Evolutionary Computation in Combinatorial Optimization. {EvoCOP} 2022, Lecture Notes in Computer Science},
  booktitle     = {Evolutionary Computation in Combinatorial Optimization. {EvoCOP} 2022},
  series        = {Lecture Notes in Computer Science},
  volume        = {13222},
  pages         = {1--16},
  publisher     = {Springer},
  address       = {Cham},
  year          = {2022},
  doi           = {10.1007/978-3-031-04148-8_1}
}

@article{grossmann2025concurrent,
  author        = {Gro{\ss}mann, Ernestine and Langedal, Kenneth and Schulz, Christian},
  title         = {Concurrent Iterated Local Search for the Maximum Weight Independent Set Problem},
  journal       = {23rd International Symposium on Experimental Algorithms ({SEA} 2025), Leibniz International Proceedings in Informatics ({LIPIcs})},
  booktitle     = {23rd International Symposium on Experimental Algorithms ({SEA} 2025)},
  series        = {Leibniz International Proceedings in Informatics ({LIPIcs})},
  volume        = {338},
  pages         = {22:1--22:18},
  publisher     = {Schloss Dagstuhl -- Leibniz-Zentrum f{\"u}r Informatik},
  year          = {2025},
  doi           = {10.4230/LIPIcs.SEA.2025.22}
}

@article{zhou2024detecting,
  author        = {Zhou, Yangming and Li, Jiaqi and Hao, Jin-Kao and Glover, Fred},
  title         = {Detecting Critical Nodes in Sparse Graphs via ``Reduce-Solve-Combine'' Memetic Search},
  journal       = {INFORMS Journal on Computing},
  volume        = {36},
  number        = {1},
  pages         = {39--60},
  year          = {2024},
  doi           = {10.1287/ijoc.2022.0130}
}

@article{libralesso2021anytime,
  author        = {Libralesso, Luc and Fontan, Florian},
  title         = {An anytime tree search algorithm for the 2018 {ROADEF/EURO} challenge glass cutting problem},
  journal       = {European Journal of Operational Research},
  volume        = {291},
  number        = {3},
  pages         = {883--893},
  year          = {2021},
  doi           = {10.1016/j.ejor.2020.10.050}
}

@article{cook2024constrained,
  author        = {Cook, William and Held, Stephan and Helsgaun, Keld},
  title         = {Constrained Local Search for Last-Mile Routing},
  journal       = {Transportation Science},
  volume        = {58},
  number        = {1},
  pages         = {12--26},
  year          = {2024},
  doi           = {10.1287/trsc.2022.1185}
}

@article{uchoa2017new,
  author        = {Uchoa, Eduardo and Pecin, Diego and Pessoa, Artur and Poggi, Marcus and Vidal, Thibaut and Subramanian, Anand},
  title         = {New benchmark instances for the Capacitated Vehicle Routing Problem},
  journal       = {European Journal of Operational Research},
  volume        = {257},
  number        = {3},
  pages         = {845--858},
  year          = {2017},
  doi           = {10.1016/j.ejor.2016.08.012}
}

@article{taillard1993benchmarks,
  author        = {Taillard, E.},
  title         = {Benchmarks for basic scheduling problems},
  journal       = {European Journal of Operational Research},
  volume        = {64},
  number        = {2},
  pages         = {278--285},
  year          = {1993},
  doi           = {10.1016/0377-2217(93)90182-M}
}

@article{demirkol1998benchmarks,
  author        = {Demirkol, Ebru and Mehta, Sanjay and Uzsoy, Reha},
  title         = {Benchmarks for shop scheduling problems},
  journal       = {European Journal of Operational Research},
  volume        = {109},
  number        = {1},
  pages         = {137--141},
  year          = {1998},
  doi           = {10.1016/S0377-2217(97)00019-2}
}

@article{berkey1987two,
  author        = {Berkey, J. O. and Wang, P. Y.},
  title         = {Two-Dimensional Finite Bin-Packing Algorithms},
  journal       = {Journal of the Operational Research Society},
  volume        = {38},
  number        = {5},
  pages         = {423--429},
  year          = {1987},
  doi           = {10.1057/jors.1987.70}
}

@article{martello1998exact,
  author        = {Martello, Silvano and Vigo, Daniele},
  title         = {Exact Solution of the Two-Dimensional Finite Bin Packing Problem},
  journal       = {Management Science},
  volume        = {44},
  number        = {3},
  pages         = {388--399},
  year          = {1998},
  doi           = {10.1287/mnsc.44.3.388}
}

@article{dong2021new,
  author        = {Dong, Yuanyuan and Goldberg, Andrew V. and Noe, Alexander and Parotsidis, Nikos and Resende, Mauricio G. C. and Spaen, Quico},
  title         = {New Instances for Maximum Weight Independent Set From a Vehicle Routing Application},
  journal       = {Operations Research Forum},
  volume        = {2},
  number        = {4},
  pages         = {48},
  year          = {2021},
  doi           = {10.1007/s43069-021-00084-x}
}

@article{ventresca2012global,
  author        = {Ventresca, Mario},
  title         = {Global search algorithms using a combinatorial unranking-based problem representation for the critical node detection problem},
  journal       = {Computers \& Operations Research},
  volume        = {39},
  number        = {11},
  pages         = {2763--2775},
  year          = {2012},
  doi           = {10.1016/j.cor.2012.02.008}
}

@misc{tlilane2018challenge,
  author        = {Tlilane, Lydia and Viaud, Quentin},
  title         = {Challenge {ROADEF}/{EURO} 2018: Cutting Optimization Problem Description},
  howpublished  = {Saint-Gobain, Datalab},
  year          = {2018},
  url           = {https://www.roadef.org/challenge/2018/files/Challenge_ROADEF_EURO_SG_Description.pdf}
}

@misc{roadef2018challenge,
  key           = {ROADEF},
  title         = {{ROADEF}/{EURO} Challenge 2018: Cutting Optimization Problem},
  howpublished  = {French Operational Research and Decision Support Society ({ROADEF}), European Operational Research Society ({EURO}) and Saint-Gobain},
  year          = {2018},
  url           = {https://www.roadef.org/challenge/2018/en/index.php}
}

@article{merchan2024amazon,
  author        = {Merch{\'a}n, Daniel and Arora, Jatin and Pachon, Julian and Konduri, Karthik and Winkenbach, Matthias and Parks, Steven and Noszek, Joseph},
  title         = {2021 {Amazon} Last Mile Routing Research Challenge: Data Set},
  journal       = {Transportation Science},
  volume        = {58},
  number        = {1},
  pages         = {8--11},
  year          = {2024},
  doi           = {10.1287/trsc.2022.1173}
}

@misc{amazon2021leaderboard,
  key           = {Amazon},
  title         = {Last-mile routing challenge team performance and leaderboard},
  howpublished  = {Amazon Last-Mile Routing Research Challenge, hosted by Amazon and supported by the {MIT} Center for Transportation \& Logistics},
  year          = {2021},
  url           = {https://routingchallenge.mit.edu/last-mile-routing-challenge-team-performance-and-leaderboard/}
}

@misc{winkenbach2021technical,
  author        = {Winkenbach, Matthias and Parks, Steven and Noszek, Joseph},
  title         = {Technical Proceedings of the {Amazon} Last Mile Routing Research Challenge},
  howpublished  = {{DSpace@MIT}},
  year          = {2021},
  url           = {https://hdl.handle.net/1721.1/131235}
}

@article{vidal2012hybrid,
  author        = {Vidal, Thibaut and Crainic, Teodor Gabriel and Gendreau, Michel and Lahrichi, Nadia and Rei, Walter},
  title         = {A Hybrid Genetic Algorithm for Multidepot and Periodic Vehicle Routing Problems},
  journal       = {Operations Research},
  volume        = {60},
  number        = {3},
  pages         = {611--624},
  year          = {2012},
  doi           = {10.1287/opre.1120.1048}
}

@article{subramanian2013hybrid,
  author        = {Subramanian, Anand and Uchoa, Eduardo and Ochi, Luiz Satoru},
  title         = {A hybrid algorithm for a class of vehicle routing problems},
  journal       = {Computers \& Operations Research},
  volume        = {40},
  number        = {10},
  pages         = {2519--2531},
  year          = {2013},
  doi           = {10.1016/j.cor.2013.01.013}
}

@article{christiaens2020slack,
  author        = {Christiaens, Jan and Vanden Berghe, Greet},
  title         = {Slack Induction by String Removals for Vehicle Routing Problems},
  journal       = {Transportation Science},
  volume        = {54},
  number        = {2},
  pages         = {417--433},
  year          = {2020},
  doi           = {10.1287/trsc.2019.0914}
}

@article{arnold2019knowledge,
  author        = {Arnold, Florian and S{\"o}rensen, Kenneth},
  title         = {Knowledge-guided local search for the vehicle routing problem},
  journal       = {Computers \& Operations Research},
  volume        = {105},
  pages         = {32--46},
  year          = {2019},
  doi           = {10.1016/j.cor.2019.01.002}
}

@article{accorsi2021fast,
  author        = {Accorsi, Luca and Vigo, Daniele},
  title         = {A Fast and Scalable Heuristic for the Solution of Large-Scale Capacitated Vehicle Routing Problems},
  journal       = {Transportation Science},
  volume        = {55},
  number        = {4},
  pages         = {832--856},
  year          = {2021},
  doi           = {10.1287/trsc.2021.1059}
}

@article{accorsi2024routing,
  author        = {Accorsi, Luca and Vigo, Daniele},
  title         = {Routing one million customers in a handful of minutes},
  journal       = {Computers \& Operations Research},
  volume        = {164},
  pages         = {106562},
  year          = {2024},
  doi           = {10.1016/j.cor.2024.106562}
}

@article{maximo2024ails,
  author        = {M{\'a}ximo, Vin{\'{\i}}cius R. and Cordeau, Jean-Fran{\c{c}}ois and Nascimento, Mari{\'a} C. V.},
  title         = {{AILS-II}: An Adaptive Iterated Local Search Heuristic for the Large-Scale Capacitated Vehicle Routing Problem},
  journal       = {INFORMS Journal on Computing},
  volume        = {36},
  number        = {4},
  pages         = {974--986},
  year          = {2024},
  doi           = {10.1287/ijoc.2023.0106}
}

@article{wouda2024pyvrp,
  author        = {Wouda, Niels A. and Lan, Leon and Kool, Wouter},
  title         = {{PyVRP}: A High-Performance {VRP} Solver Package},
  journal       = {INFORMS Journal on Computing},
  volume        = {36},
  number        = {4},
  pages         = {943--955},
  year          = {2024},
  doi           = {10.1287/ijoc.2023.0055}
}

@techreport{helsgaun2017extension,
  author        = {Helsgaun, Keld},
  title         = {An Extension of the {Lin-Kernighan-Helsgaun} {TSP} Solver for Constrained Traveling Salesman and Vehicle Routing Problems},
  institution   = {Roskilde Universitet},
  address       = {Roskilde},
  year          = {2017},
  url           = {https://forskning.ruc.dk/en/publications/an-extension-of-the-lin-kernighan-helsgaun-tsp-solver-for-constra}
}

@article{hottung2026vrpagent,
  author        = {Hottung, Andr{\'e} and Berto, Federico and Hua, Chuanbo and Gast Zepeda, Nayeli and Wetzel, Daniel and R{\"o}mer, Michael and Ye, Haoran and Zago, Davide and Poli, Michael and Massaroli, Stefano and Park, Jinkyoo and Tierney, Kevin},
  title         = {{VRPAgent}: {LLM}-Driven Discovery of Heuristic Operators for Vehicle Routing Problems},
  journal       = {Transactions on Machine Learning Research},
  year          = {2026},
  url           = {https://openreview.net/forum?id=2cYbzycSbz}
}

@misc{xie2026enhancing,
  author        = {Xie, Zhuoliang and Liu, Fei and Wang, Zhenkun and Zhang, Qingfu},
  title         = {Enhancing {CVRP} Solver through {LLM}-driven Automatic Heuristic Design},
  howpublished  = {Preprint},
  year          = {2026},
  doi           = {10.48550/arXiv.2602.23092},
  eprint        = {2602.23092},
  archivePrefix = {arXiv},
  primaryClass  = {cs.AI}
}

@article{guo2026automated,
  author        = {Guo, Tong and Chen, Caishun and Ong, Yew Soon},
  title         = {Automated Large-scale {CVRP} Solver Design via {LLM}-assisted Flexible {MCTS}},
  journal       = {IEEE Transactions on Evolutionary Computation},
  year          = {2026},
  note          = {early access}
}

@misc{perron2025ortools,
  author        = {Perron, Laurent and Furnon, Vincent},
  title         = {{OR-Tools}},
  howpublished  = {Google},
  note          = {Version v9.12},
  year          = {2025},
  url           = {https://developers.google.com/optimization/}
}

@article{xie2022hybrid,
  author        = {Xie, Jin and Li, Xinyu and Gao, Liang and Gui, Lin},
  title         = {A hybrid algorithm with a new neighborhood structure for job shop scheduling problems},
  journal       = {Computers \& Industrial Engineering},
  volume        = {169},
  pages         = {108205},
  year          = {2022},
  doi           = {10.1016/j.cie.2022.108205}
}

@article{peng2015tabu,
  author        = {Peng, Bo and L{\"u}, Zhipeng and Cheng, T. C. E.},
  title         = {A tabu search/path relinking algorithm to solve the job shop scheduling problem},
  journal       = {Computers \& Operations Research},
  volume        = {53},
  pages         = {154--164},
  year          = {2015},
  doi           = {10.1016/j.cor.2014.08.006}
}

@article{goncalves2014extended,
  author        = {Gon{\c{c}}alves, Jos{\'e} Fernando and Resende, Mauricio G. C.},
  title         = {An extended {Akers} graphical method with a biased random-key genetic algorithm for job-shop scheduling},
  journal       = {International Transactions in Operational Research},
  volume        = {21},
  number        = {2},
  pages         = {215--246},
  year          = {2014},
  doi           = {10.1111/itor.12044}
}

@article{zhang2020learning,
  author        = {Zhang, Cong and Song, Wen and Cao, Zhiguang and Zhang, Jie and Tan, Puay Siew and Chi, Xu},
  title         = {Learning to Dispatch for Job Shop Scheduling via Deep Reinforcement Learning},
  journal       = {Advances in Neural Information Processing Systems},
  booktitle     = {Advances in Neural Information Processing Systems},
  volume        = {33},
  pages         = {1621--1632},
  publisher     = {Curran Associates, Inc.},
  year          = {2020},
  url           = {https://proceedings.neurips.cc/paper_files/paper/2020/hash/11958dfee29b6709f48a9ba0387a2431-Abstract.html}
}

@article{zhang2024deep,
  author        = {Zhang, Cong and Cao, Zhiguang and Song, Wen and Wu, Yaoxin and Zhang, Jie},
  title         = {Deep Reinforcement Learning Guided Improvement Heuristic for Job Shop Scheduling},
  journal       = {International Conference on Learning Representations},
  booktitle     = {International Conference on Learning Representations},
  pages         = {45696--45716},
  year          = {2024},
  url           = {https://proceedings.iclr.cc/paper_files/paper/2024/hash/c75abb33341363ee874a71f81dc45a3a-Abstract-Conference.html}
}

@misc{perron2025cpsat,
  author        = {Perron, Laurent and Didier, Fr{\'e}d{\'e}ric},
  title         = {{CP-SAT}},
  howpublished  = {Google},
  note          = {Version v9.12},
  year          = {2025},
  url           = {https://developers.google.com/optimization/cp/cp_solver/}
}

@article{hong2014hybrid,
  author        = {Hong, Shaohui and Zhang, Defu and Lau, Hoong Chuin and Zeng, XiangXiang and Si, Yain-Whar},
  title         = {A hybrid heuristic algorithm for the {2D} variable-sized bin packing problem},
  journal       = {European Journal of Operational Research},
  volume        = {238},
  number        = {1},
  pages         = {95--103},
  year          = {2014},
  doi           = {10.1016/j.ejor.2014.03.049}
}

@article{cui2018applying,
  author        = {Cui, Yi-Ping and Yao, Yi and Zhang, Defu},
  title         = {Applying triple-block patterns in solving the two-dimensional bin packing problem},
  journal       = {Journal of the Operational Research Society},
  volume        = {69},
  number        = {3},
  pages         = {402--415},
  year          = {2018},
  doi           = {10.1057/s41274-016-0148-5}
}

@article{lodi2017partial,
  author        = {Lodi, Andrea and Monaci, Michele and Pietrobuoni, Enrico},
  title         = {Partial enumeration algorithms for Two-Dimensional Bin Packing Problem with guillotine constraints},
  journal       = {Discrete Applied Mathematics},
  volume        = {217},
  pages         = {40--47},
  year          = {2017},
  doi           = {10.1016/j.dam.2015.09.012}
}

@article{charalambous2011constructive,
  author        = {Charalambous, Christoforos and Fleszar, Krzysztof},
  title         = {A constructive bin-oriented heuristic for the two-dimensional bin packing problem with guillotine cuts},
  journal       = {Computers \& Operations Research},
  volume        = {38},
  number        = {10},
  pages         = {1443--1451},
  year          = {2011},
  doi           = {10.1016/j.cor.2010.12.013}
}

@misc{fontan2020anytime,
  author        = {Fontan, Florian and Libralesso, Luc},
  title         = {An anytime tree search algorithm for two-dimensional two- and three-staged guillotine packing problems},
  howpublished  = {Preprint},
  year          = {2020},
  doi           = {10.48550/arXiv.2004.02603},
  eprint        = {2004.02603},
  archivePrefix = {arXiv},
  primaryClass  = {cs.AI}
}

@article{zattoni2025inverse,
  author        = {Zattoni Scroccaro, Pedro and van Beek, Piet and Mohajerin Esfahani, Peyman and Atasoy, Bilge},
  title         = {Inverse Optimization for Routing Problems},
  journal       = {Transportation Science},
  volume        = {59},
  number        = {2},
  pages         = {301--321},
  year          = {2025},
  doi           = {10.1287/trsc.2023.0241}
}

@article{mesa2023two,
  author        = {Mesa, Juan Pablo and Montoya, Alejandro and Ramos-Poll{\'a}n, Ra{\'u}l and Toro, Mauricio},
  title         = {A two-stage data-driven metaheuristic to predict last-mile delivery route sequences},
  journal       = {Engineering Applications of Artificial Intelligence},
  volume        = {125},
  pages         = {106653},
  year          = {2023},
  doi           = {10.1016/j.engappai.2023.106653}
}

@misc{wu2022learning,
  author        = {Wu, Chen and Song, Yin and March, Verdi and Duthie, Eden},
  title         = {Learning from Drivers to Tackle the {Amazon} Last Mile Routing Research Challenge},
  howpublished  = {Preprint},
  year          = {2022},
  doi           = {10.48550/arXiv.2205.04001},
  eprint        = {2205.04001},
  archivePrefix = {arXiv},
  primaryClass  = {cs.AI}
}

@article{grelier2024memetic,
  author        = {Grelier, Cyril and Goudet, Olivier and Hao, Jin-Kao},
  title         = {A Memetic Algorithm with Adaptive Operator Selection for Graph Coloring},
  journal       = {Evolutionary Computation in Combinatorial Optimization. {EvoCOP} 2024, Lecture Notes in Computer Science},
  booktitle     = {Evolutionary Computation in Combinatorial Optimization. {EvoCOP} 2024},
  series        = {Lecture Notes in Computer Science},
  volume        = {14632},
  pages         = {65--80},
  publisher     = {Springer},
  address       = {Cham},
  year          = {2024},
  doi           = {10.1007/978-3-031-57712-3_5}
}

@article{wang2020reduction,
  author        = {Wang, Yiyuan and Cai, Shaowei and Pan, Shiwei and Li, Ximing and Yin, Minghao},
  title         = {Reduction and Local Search for Weighted Graph Coloring Problem},
  journal       = {Proceedings of the AAAI Conference on Artificial Intelligence},
  volume        = {34},
  number        = {03},
  pages         = {2433--2441},
  year          = {2020},
  doi           = {10.1609/aaai.v34i03.5624}
}

@article{nogueira2021iterated,
  author        = {Nogueira, Bruno and Tavares, Eduardo and Maciel, Paulo},
  title         = {Iterated local search with tabu search for the weighted vertex coloring problem},
  journal       = {Computers \& Operations Research},
  volume        = {125},
  pages         = {105087},
  year          = {2021},
  doi           = {10.1016/j.cor.2020.105087}
}

@article{dong2025metaheuristic,
  author        = {Dong, Yuanyuan and Goldberg, Andrew V. and Noe, Alexander and Parotsidis, Nikos and Resende, Mauricio G. C. and Spaen, Quico},
  title         = {A metaheuristic algorithm for large maximum weight independent set problems},
  journal       = {Networks},
  volume        = {85},
  number        = {1},
  pages         = {91--112},
  year          = {2025},
  doi           = {10.1002/net.22247}
}

@article{nogueira2018hybrid,
  author        = {Nogueira, Bruno and Pinheiro, Rian G. S. and Subramanian, Anand},
  title         = {A hybrid iterated local search heuristic for the maximum weight independent set problem},
  journal       = {Optimization Letters},
  volume        = {12},
  number        = {3},
  pages         = {567--583},
  year          = {2018},
  doi           = {10.1007/s11590-017-1128-7}
}

@misc{haller2024bregman,
  author        = {Haller, Stefan and Savchynskyy, Bogdan},
  title         = {A {Bregman}-{Sinkhorn} Algorithm for the Maximum Weight Independent Set Problem},
  howpublished  = {Preprint},
  year          = {2024},
  doi           = {10.48550/arXiv.2408.02086},
  eprint        = {2408.02086},
  archivePrefix = {arXiv},
  primaryClass  = {math.OC}
}

@article{lamm2019exactly,
  author        = {Lamm, Sebastian and Schulz, Christian and Strash, Darren and Williger, Robert and Zhang, Huashuo},
  title         = {Exactly Solving the Maximum Weight Independent Set Problem on Large Real-World Graphs},
  journal       = {2019 Proceedings of the Twenty-First Workshop on Algorithm Engineering and Experiments ({ALENEX})},
  booktitle     = {2019 Proceedings of the Twenty-First Workshop on Algorithm Engineering and Experiments ({ALENEX})},
  pages         = {144--158},
  publisher     = {Society for Industrial and Applied Mathematics},
  year          = {2019},
  doi           = {10.1137/1.9781611975499.12}
}

@article{zhou2019memetic,
  author        = {Zhou, Yangming and Hao, Jin-Kao and Glover, Fred},
  title         = {Memetic Search for Identifying Critical Nodes in Sparse Graphs},
  journal       = {IEEE Transactions on Cybernetics},
  volume        = {49},
  number        = {10},
  pages         = {3699--3712},
  year          = {2019},
  doi           = {10.1109/TCYB.2018.2848116}
}

@article{zhou2021variable,
  author        = {Zhou, Yangming and Hao, Jin-Kao and Fu, Zhang-Hua and Wang, Zhe and Lai, Xiangjing},
  title         = {Variable Population Memetic Search: A Case Study on the Critical Node Problem},
  journal       = {IEEE Transactions on Evolutionary Computation},
  volume        = {25},
  number        = {1},
  pages         = {187--200},
  year          = {2021},
  doi           = {10.1109/TEVC.2020.3011959}
}

@article{pullan2015heuristic,
  author        = {Pullan, Wayne},
  title         = {Heuristic identification of critical nodes in sparse real-world graphs},
  journal       = {Journal of Heuristics},
  volume        = {21},
  number        = {5},
  pages         = {577--598},
  year          = {2015},
  doi           = {10.1007/s10732-015-9290-5}
}

@article{zhou2017fast,
  author        = {Zhou, Yangming and Hao, Jin-Kao},
  title         = {A fast heuristic algorithm for the critical node problem},
  journal       = {Proceedings of the Genetic and Evolutionary Computation Conference Companion ({GECCO} '17)},
  booktitle     = {Proceedings of the Genetic and Evolutionary Computation Conference Companion ({GECCO} '17)},
  pages         = {121--122},
  publisher     = {ACM},
  year          = {2017},
  doi           = {10.1145/3067695.3075993}
}

@article{chen2024heuristic,
  author        = {Chen, Zhi-Han and Cai, Shao-Wei and Gao, Jian and Ge, Shi-Ke and Liu, Chan-Juan and Lin, Jin-Kun},
  title         = {Heuristic Search with Cut Point Based Strategy for Critical Node Problem},
  journal       = {Journal of Computer Science and Technology},
  volume        = {39},
  number        = {6},
  pages         = {1328--1340},
  year          = {2024},
  doi           = {10.1007/s11390-024-2850-0}
}

@phdthesis{pietrobuoni2015two,
  author        = {Pietrobuoni, Enrico},
  title         = {Two-Dimensional Bin Packing Problem with Guillotine Restrictions},
  school        = {Alma Mater Studiorum Universit{\`a} di Bologna},
  year          = {2015},
  doi           = {10.6092/unibo/amsdottorato/6810}
}

@article{romera2024mathematical,
  author        = {Romera-Paredes, Bernardino and Barekatain, Mohammadamin and Novikov, Alexander and Balog, Matej and Kumar, M. Pawan and Dupont, Emilien and Ruiz, Francisco J. R. and Ellenberg, Jordan S. and Wang, Pengming and Fawzi, Omar and Kohli, Pushmeet and Fawzi, Alhussein},
  title         = {Mathematical discoveries from program search with large language models},
  journal       = {Nature},
  volume        = {625},
  number        = {7995},
  pages         = {468--475},
  year          = {2024},
  doi           = {10.1038/s41586-023-06924-6}
}

@article{liu2024evolution,
    author={Liu, Fei and Tong, Xialiang and Yuan, Mingxuan and Lin, Xi and Luo, Fu and Wang, Zhenkun and Lu, Zhichao and Zhang, Qingfu},
  title         = {Evolution of Heuristics: Towards Efficient Automatic Algorithm Design Using Large Language Model},
  journal       = {Proceedings of the 41st International Conference on Machine Learning, Proceedings of Machine Learning Research},
  booktitle     = {Proceedings of the 41st International Conference on Machine Learning},
  series        = {Proceedings of Machine Learning Research},
  volume        = {235},
  pages         = {32201--32223},
  publisher     = {PMLR},
  year          = {2024},
  url           = {https://proceedings.mlr.press/v235/liu24bs.html}
}

@article{ye2024reevo,
  author        = {Ye, Haoran and Wang, Jiarui and Cao, Zhiguang and Berto, Federico and Hua, Chuanbo and Kim, Haeyeon and Park, Jinkyoo and Song, Guojie},
  title         = {{ReEvo}: Large Language Models as Hyper-Heuristics with Reflective Evolution},
  journal       = {Advances in Neural Information Processing Systems},
  booktitle     = {Advances in Neural Information Processing Systems},
  volume        = {37},
  pages         = {43571--43608},
  year          = {2024},
  doi           = {10.52202/079017-1381}
}

@article{vanstein2025llamea,
  author        = {van Stein, Niki and B{\"a}ck, Thomas},
  title         = {{LLaMEA}: A Large Language Model Evolutionary Algorithm for Automatically Generating Metaheuristics},
  journal       = {IEEE Transactions on Evolutionary Computation},
  volume        = {29},
  number        = {2},
  pages         = {331--345},
  year          = {2025},
  doi           = {10.1109/TEVC.2024.3497793}
}

@inproceedings{jiang2025droc,
  author        = {Jiang, Xia and Wu, Yaoxin and Zhang, Chenhao and Zhang, Yingqian},
  title         = {{DRoC}: Elevating Large Language Models for Complex Vehicle Routing via Decomposed Retrieval of Constraints},
  booktitle     = {The Thirteenth International Conference on Learning Representations},
  year          = {2025}
}

@inproceedings{zhang2025adversarial,
  author        = {Zhang, Ni and Yang, Jingfeng and Cao, Zhiguang and Chi, Xu},
  title         = {Adversarial Generative Flow Network for Solving Vehicle Routing Problems},
  booktitle     = {The Thirteenth International Conference on Learning Representations},
  year          = {2025}
}

@inproceedings{zhang2025hybrid,
  author        = {Zhang, Ni and Cao, Zhiguang},
  title         = {Hybrid-Balance {GFlowNet} for Solving Vehicle Routing Problems},
  booktitle     = {Advances in Neural Information Processing Systems},
  volume        = {38},
  year          = {2025}
}

@inproceedings{zhang2026deg,
  author        = {Zhang, Ni and Zhang, Zhiqin and Pan, Ling and Lau, Hoong Chuin and Cao, Zhiguang},
  title         = {{DEG}: Diffusion-Enhanced {GFlowNet} for Solving Vehicle Routing Problems},
  booktitle     = {Advances in Neural Information Processing Systems},
  volume        = {39},
  year          = {2026}
}

@inproceedings{malik2026pyvrp,
  author        = {Malik, Manuj and Zhou, Jianan and Chirra, Shashank Reddy and Cao, Zhiguang},
  title         = {{PyVRP}$^{+}$: {LLM}-Driven Metacognitive Heuristic Evolution for Hybrid Genetic Search in Vehicle Routing Problems},
  booktitle     = {Proceedings of the 25th International Conference on Autonomous Agents and Multiagent Systems},
  year          = {2026}
}

@inproceedings{chen2026dragon,
  author        = {Chen, Shengkai and Cao, Zhiguang and Zhou, Jianan and Wu, Yaoxin and Jayavelu, Senthilnath and Lin, Zhuoyi and Li, Xiaoli and Xiang, Shili},
  title         = {{DRAGON}: {LLM}-Driven Decomposition and Reconstruction Agents for Large-Scale Combinatorial Optimization},
  booktitle     = {Proceedings of the 25th International Conference on Autonomous Agents and Multiagent Systems},
  year          = {2026}
}

@inproceedings{jiang2025large,
  author        = {Jiang, Xia and Wu, Yaoxin and Li, Minshuo and Cao, Zhiguang and Zhang, Yingqian},
  title         = {Large Language Models as End-to-end Combinatorial Optimization Solvers},
  booktitle     = {Advances in Neural Information Processing Systems},
  volume        = {38},
  year          = {2025}
}

@inproceedings{zhang2026agentic,
  author        = {Zhang, Ni and Cao, Zhiguang and Zhou, Jianan and Zhang, Cong and Ong, Yew-Soon},
  title         = {An Agentic Framework with {LLMs} for Solving Complex Vehicle Routing Problems},
  booktitle     = {The Fourteenth International Conference on Learning Representations},
  year          = {2026}
}

@article{langdon2015optimizing,
  author  = {Langdon, William B. and Harman, Mark},
  title   = {Optimizing Existing Software With Genetic Programming},
  journal = {IEEE Transactions on Evolutionary Computation},
  volume  = {19},
  number  = {1},
  pages   = {118--135},
  year    = {2015},
  doi     = {10.1109/TEVC.2013.2281544}
}

@article{petke2018genetic,
  author  = {Petke, Justyna and Haraldsson, Saemundur O. and Harman, Mark and Langdon, William B. and White, David R. and Woodward, John R.},
  title   = {Genetic Improvement of Software: A Comprehensive Survey},
  journal = {IEEE Transactions on Evolutionary Computation},
  volume  = {22},
  number  = {3},
  pages   = {415--432},
  year    = {2018},
  doi     = {10.1109/TEVC.2017.2693219}
}

@article{burke2010genetic,
  author  = {Burke, Edmund K. and Hyde, Matthew and Kendall, Graham and Woodward, John},
  title   = {A Genetic Programming Hyper-Heuristic Approach for Evolving {2-D} Strip Packing Heuristics},
  journal = {IEEE Transactions on Evolutionary Computation},
  volume  = {14},
  number  = {6},
  pages   = {942--958},
  year    = {2010},
  doi     = {10.1109/TEVC.2010.2041061}
}

@article{branke2016automated,
  author  = {Branke, J{\"u}rgen and Nguyen, Su and Pickardt, Christoph W. and Zhang, Mengjie},
  title   = {Automated Design of Production Scheduling Heuristics: A Review},
  journal = {IEEE Transactions on Evolutionary Computation},
  volume  = {20},
  number  = {1},
  pages   = {110--124},
  year    = {2016},
  doi     = {10.1109/TEVC.2015.2429314}
}

@article{zhang2024survey,
  author  = {Zhang, Fangfang and Mei, Yi and Nguyen, Su and Zhang, Mengjie},
  title   = {Survey on Genetic Programming and Machine Learning Techniques for Heuristic Design in Job Shop Scheduling},
  journal = {IEEE Transactions on Evolutionary Computation},
  volume  = {28},
  number  = {1},
  pages   = {147--167},
  year    = {2024},
  doi     = {10.1109/TEVC.2023.3255246}
}

@article{bezerra2016automatic,
  author  = {Bezerra, Leonardo C. T. and L{\'o}pez-Ib{\'a}{\~n}ez, Manuel and St{\"u}tzle, Thomas},
  title   = {Automatic Component-Wise Design of Multiobjective Evolutionary Algorithms},
  journal = {IEEE Transactions on Evolutionary Computation},
  volume  = {20},
  number  = {3},
  pages   = {403--417},
  year    = {2016},
  doi     = {10.1109/TEVC.2015.2474158}
}

@article{wu2025evolutionary,
  author  = {Wu, Xingyu and Wu, Sheng-Hao and Wu, Jibin and Feng, Liang and Tan, Kay Chen},
  title   = {Evolutionary Computation in the Era of Large Language Model: Survey and Roadmap},
  journal = {IEEE Transactions on Evolutionary Computation},
  volume  = {29},
  number  = {2},
  pages   = {534--554},
  year    = {2025},
  doi     = {10.1109/TEVC.2024.3506731}
}

@article{sobania2025comparison,
  author  = {Sobania, Dominik and Petke, Justyna and Briesch, Martin and Rothlauf, Franz},
  title   = {A Comparison of Large Language Models and Genetic Programming for Program Synthesis},
  journal = {IEEE Transactions on Evolutionary Computation},
  volume  = {29},
  number  = {4},
  pages   = {1434--1448},
  year    = {2025},
  doi     = {10.1109/TEVC.2024.3410873}
}

@article{alba2002parallelism,
  author  = {Alba, Enrique and Tomassini, Marco},
  title   = {Parallelism and Evolutionary Algorithms},
  journal = {IEEE Transactions on Evolutionary Computation},
  volume  = {6},
  number  = {5},
  pages   = {443--462},
  year    = {2002},
  doi     = {10.1109/TEVC.2002.800880}
}

@article{jin2005evolutionary,
  author  = {Jin, Yaochu and Branke, J{\"u}rgen},
  title   = {Evolutionary Optimization in Uncertain Environments---A Survey},
  journal = {IEEE Transactions on Evolutionary Computation},
  volume  = {9},
  number  = {3},
  pages   = {303--317},
  year    = {2005},
  doi     = {10.1109/TEVC.2005.846356}
}

@article{zhang2026llm,
  title={LLM-Based Exogenous World Modeling for Dynamic Scheduling},
  author={Zhang, Ni and Yuan, Haofeng and Zhou, Jianan and Song, Shiji and Cao, Zhiguang},
  journal={arXiv preprint arXiv:2610.29308},
  year={2026}
}

@article{xu2026dream,
  title={Dream-COP: Guiding Algorithm Discovery for Combinatorial Optimization Problems in an Experience World},
  author={Xu, Kuan and Wang, Jianming and Zhang, Ni and Wu, Yaoxin and Wang, Yong and Cao, Zhiguang},
  journal={arXiv preprint arXiv:2610.36618},
  year={2026}
}

@inproceedings{zhu2026simpleevol,
  title = {{SimpleEvol}: An Agent-Loop Framework for {LLM}-Driven Automated Heuristic Design with Minimal Human Priors},
  author = {Zhu, Jianghan and Zhang, Cong and Zhu, Rongjie and Zhang, Chi and Cao, Zhiguang},
  booktitle = {Advances in Neural Information Processing Systems},
  year = {2026}
}
\clearpage
\onecolumn
\setcounter{section}{0}
\setcounter{table}{0}
\renewcommand{\thesection}{S\arabic{section}}
\renewcommand{\thesectiondis}{S\arabic{section}}
\renewcommand{\thetable}{S\arabic{table}}
\noindent
\section{Accepted Modifications per Solver}\label{supp:mods}
Tables~\ref{tab:mods:1}--\ref{tab:mods:8} list the modifications accepted by each solver's lead island in chronological order. The \emph{From} column indicates whether a modification originated from the lead island or was adopted from a scout island. The \emph{Class} column gives its category. The \emph{Gain} column reports the relative improvement over the previously accepted version, as measured by the judge through paired evaluations on development instances. These gains are expressed as percentages, do not reflect performance on the public benchmark, and are not additive across successive modifications.

\section{Results per Instance}\label{supp:instances}
Tables~\ref{tab:inst:1}--\ref{tab:inst:13} give each public benchmark instance's mean objective over final-test seeds for the host and enhanced solvers, and the improvement as a percentage of the host solver's value (positive means the enhanced solver is better). For last-mile routing, each entry is an evaluation batch of routes. The independent-set objective, the set's weight, is maximized; all other objectives are minimized. For job-shop scheduling, the tables also give the results under the time limits of the host paper (one to five hours per run), which the comparison table of the main text uses.

\vspace{0.5\baselineskip}
{\footnotesize\setlength{\tabcolsep}{5pt}\renewcommand{\arraystretch}{1.12}
\begin{longtable}{@{}rllp{0.60\textwidth}r@{}}
\caption{Accepted modifications: Vehicle routing (host: HGS-CVRP; 12 modifications)}\label{tab:mods:1}\\
\hline
No. & From & Class & Modification & Gain (\%) \\
\hline
\endfirsthead
\hline
No. & From & Class & Modification & Gain (\%) \\
\hline
\endhead
\hline
\endfoot
1 & lead & speed-up & Flat distance matrix; cheaper reset and preprocessing of the SWAP* neighborhood & 0.033 \\
2 & lead & speed-up & Cached distances and inlined moves in the relocate and interchange loop & 0.015 \\
3 & lead & new operator & Selective route exchange crossover for half of the offspring & 0.058 \\
4 & scout & new operator & Edge assembly crossover, chosen adaptively against order crossover & 0.021 \\
5 & scout & search control & Route-based decomposition of the instance with an adaptive share of the time & 0.024 \\
6 & scout & search control & Decomposition groups formed as wedges or as compact clusters & 0.022 \\
7 & scout & candidate ranking & Don't-look marks from the consensus of elite solutions in the local search & 0.013 \\
8 & lead & speed-up & Offspring routes inherited unchanged from a parent skip the local search & 0.017 \\
9 & scout & search control & Earlier restart, only when the remaining time allows a full phase & 0.021 \\
10 & lead & speed-up & Single-precision distance matrix (exact for integer distances) & 0.010 \\
11 & lead & speed-up & Pruning of SWAP* route pairs by lower bounds cached per customer & 0.013 \\
12 & lead & new operator & Route exchange crossover on compact blocks of neighboring routes & 0.015 \\
\end{longtable}}

{\footnotesize\setlength{\tabcolsep}{5pt}\renewcommand{\arraystretch}{1.12}
\begin{longtable}{@{}rllp{0.60\textwidth}r@{}}
\caption{Accepted modifications: Job-shop scheduling (host: HTSFP; 15 modifications)}\label{tab:mods:2}\\
\hline
No. & From & Class & Modification & Gain (\%) \\
\hline
\endfirsthead
\hline
No. & From & Class & Modification & Gain (\%) \\
\hline
\endhead
\hline
\endfoot
1 & lead & speed-up & Compact tables of visited solutions (bit arrays, Zobrist keys) & 0.029 \\
2 & lead & speed-up & Heads and tails recomputed on flat arrays in topological order & 0.146 \\
3 & lead & speed-up & Flat job arrays, stamped critical path, reuse of the topological order for tails & 0.066 \\
4 & lead & speed-up & Incremental topological order with partial sweeps for heads and tails & 0.095 \\
5 & lead & speed-up & Bit masks for critical blocks; flat predecessor and successor arrays & 0.067 \\
6 & lead & search control & Age limit on the memory of visited solutions & 0.043 \\
7 & lead & speed-up & Clock read every 64 iterations; early abort of the move estimate; packed hash keys & 0.070 \\
8 & scout & speed-up & Exact pruning of the scans for extended moves along a machine & 0.014 \\
9 & lead & speed-up & Inlined random number generator (same sequence) & 0.006 \\
10 & scout & speed-up & Reordered move estimate with early abort; larger size limits; branch-free tabu test & 0.015 \\
11 & scout & search control & End game in the last tenth of the time: restarts from the best solution & 0.047 \\
12 & lead & search control & End game over a pool of eight distinct elite solutions & 0.030 \\
13 & scout & speed-up & Duplicate tabu checks inside critical blocks removed & 0.037 \\
14 & scout & search control & End game drifts along plateaus of equal makespan to new anchors & 0.050 \\
15 & lead & search control & Perturbation postponed while the walk is still descending & 0.059 \\
\end{longtable}}

{\footnotesize\setlength{\tabcolsep}{5pt}\renewcommand{\arraystretch}{1.12}
\begin{longtable}{@{}rllp{0.60\textwidth}r@{}}
\caption{Accepted modifications: Two-dimensional guillotine bin packing (host: GDRR; 16 modifications)}\label{tab:mods:3}\\
\hline
No. & From & Class & Modification & Gain (\%) \\
\hline
\endfirsthead
\hline
No. & From & Class & Modification & Gain (\%) \\
\hline
\endhead
\hline
\endfoot
1 & lead & search control & Strategic oscillation of the material limit when the search stalls & 0.071 \\
2 & lead & candidate ranking & New bins drawn from the largest affordable sheet type with probability 0.25 & 0.052 \\
3 & scout & candidate ranking & Guided-local-search weights on the item types left out & 0.039 \\
4 & lead & search control & Episodes with the stock capped to a sampled multiset of sheet types & 0.085 \\
5 & scout & candidate ranking & Wider penalties of the guided local search & 0.035 \\
6 & scout & search control & Second trigger of the guided local search, on stagnation of the excluded area & 0.066 \\
7 & lead & candidate ranking & Episodes ranked by slack per sheet instead of total area & 0.027 \\
8 & scout & new operator & Strip stretching during the recreate step & 0.029 \\
9 & scout & new operator & Related-item (Shaw) ruin; exact aggregation of the feasibility check & 0.030 \\
10 & scout & new operator & Merging of strip bands after a failed stretch & 0.077 \\
11 & scout & candidate ranking & Record-to-record tolerance on the leftover-value tie-break & 0.112 \\
12 & lead & speed-up & Memo of failed stretch and merge searches & 0.003 \\
13 & lead & candidate ranking & Incomplete states ranked by the uncovered area of the excluded items & 0.066 \\
14 & scout & new operator & Ruin that enlarges the largest hole of a bin & 0.091 \\
15 & lead & candidate ranking & Among item types with the fewest options, the largest is placed first & 0.128 \\
16 & lead & parameter & Separate blink rate for the choice of items in the recreate step & 0.159 \\
\end{longtable}}

{\footnotesize\setlength{\tabcolsep}{5pt}\renewcommand{\arraystretch}{1.12}
\begin{longtable}{@{}rllp{0.60\textwidth}r@{}}
\caption{Accepted modifications: Weighted vertex coloring (host: MCTS + RedLS; 11 modifications)}\label{tab:mods:4}\\
\hline
No. & From & Class & Modification & Gain (\%) \\
\hline
\endfirsthead
\hline
No. & From & Class & Modification & Gain (\%) \\
\hline
\endhead
\hline
\endfoot
1 & lead & speed-up & Faster local search with identical moves (candidate scan, conflict tables) & 0.452 \\
2 & scout & new operator & Tabu search phase on the weight profile after each local search & 0.112 \\
3 & scout & new operator & Ejection move in the local search & 0.132 \\
4 & lead & search control & Escalating stall limit of the tabu phase & 0.249 \\
5 & scout & candidate ranking & Attribute tabu against cycling in the local search & 0.281 \\
6 & lead & candidate ranking & Candidates of the tabu phase ordered by predicted difficulty & 0.059 \\
7 & scout & search control & Gating of the tabu phase & 0.140 \\
8 & lead & speed-up & Faster tabu phase (lists of allowed classes, class-major conflict table) & 0.073 \\
9 & scout & speed-up & Faster ejection move (neighbor counts per color) & 0.050 \\
10 & scout & search control & Slack injection in the local search & 0.106 \\
11 & lead & parameter & Rounds of local search twice as long & 0.068 \\
\end{longtable}}

{\footnotesize\setlength{\tabcolsep}{5pt}\renewcommand{\arraystretch}{1.12}
\begin{longtable}{@{}rllp{0.60\textwidth}r@{}}
\caption{Accepted modifications: Maximum-weight independent set (host: CHILS; 12 modifications)}\label{tab:mods:5}\\
\hline
No. & From & Class & Modification & Gain (\%) \\
\hline
\endfirsthead
\hline
No. & From & Class & Modification & Gain (\%) \\
\hline
\endhead
\hline
\endfoot
1 & lead & parameter & Parameters for one core (16 solutions, short alternation step) & 0.863 \\
2 & scout & speed-up & Greedy queue holds only the vertices that can act & 0.048 \\
3 & scout & candidate ranking & Forced vertex of the perturbation chosen by a min-loss tournament & 0.143 \\
4 & lead & search control & Stagnating members restart from random greedy solutions & 0.083 \\
5 & scout & new operator & (2,1)-swap in the greedy step for all degrees, with an exact weight filter & 0.035 \\
6 & lead & search control & Second forced vertex at distance two after long stagnation & 0.108 \\
7 & lead & search control & Size of the kick grows as the stagnation lengthens & 0.120 \\
8 & lead & search control & Stagnation restarts alternate between elite copies and fresh starts & 0.079 \\
9 & scout & search control & Perturbation focused on the difference core when a step is short & 0.042 \\
10 & lead & search control & Restart perturbs one connected region instead of scattered vertices & 0.121 \\
11 & lead & search control & Fresh restarts replaced by an elite copy with a larger region kick & 0.062 \\
12 & scout & search control & Random restart of the core search once the difference core is small & 0.080 \\
\end{longtable}}

{\footnotesize\setlength{\tabcolsep}{5pt}\renewcommand{\arraystretch}{1.12}
\begin{longtable}{@{}rllp{0.60\textwidth}r@{}}
\caption{Accepted modifications: Critical node detection (host: IRMS; 13 modifications)}\label{tab:mods:6}\\
\hline
No. & From & Class & Modification & Gain (\%) \\
\hline
\endfirsthead
\hline
No. & From & Class & Modification & Gain (\%) \\
\hline
\endhead
\hline
\endfoot
1 & lead & speed-up & Faster local-search data structures (iterative DFS, merge by relabelling, cached deltas) & 1.23 \\
2 & lead & speed-up & Exact fast Tarjan search and contiguous adjacency storage & 0.418 \\
3 & scout & new operator & Uniform crossover to start the reduced instance & 2.35 \\
4 & scout & candidate ranking & Two biases of the add move, one drawn per generation & 2.58 \\
5 & scout & new operator & Carving removal when a component has no cut vertex & 4.82 \\
6 & scout & new operator & Separator bisection move & 5.24 \\
7 & scout & new operator & Crossover on Voronoi cells of the graph & 0.913 \\
8 & scout & new operator & Strategic oscillation with compound remove and add moves & 0.452 \\
9 & lead & speed-up & Memo of the cut-vertex scan keyed by a hash of the component & 0.506 \\
10 & lead & speed-up & Incremental degrees for the choice of the carving vertex & 0.154 \\
11 & scout & speed-up & Incremental lists of adjacent components for the add move & 0.773 \\
12 & scout & candidate ranking & Removal proposals biased by degree & 0.300 \\
13 & scout & new operator & Union-and-trim crossover & 4.00 \\
\end{longtable}}

{\footnotesize\setlength{\tabcolsep}{5pt}\renewcommand{\arraystretch}{1.12}
\begin{longtable}{@{}rllp{0.60\textwidth}r@{}}
\caption{Accepted modifications: Glass cutting (host: MBA*; 12 modifications)}\label{tab:mods:7}\\
\hline
No. & From & Class & Modification & Gain (\%) \\
\hline
\endfirsthead
\hline
No. & From & Class & Modification & Gain (\%) \\
\hline
\endhead
\hline
\endfoot
1 & lead & candidate ranking & Dominance among queue nodes that hold the same set of items & 4.88 \\
2 & lead & search control & Fallback without symmetry rules at dead ends; faster queue & 5.73 \\
3 & lead & speed-up & Faster branching and queue (indexes, incremental keys, cached fronts) & 0.738 \\
4 & lead & speed-up & Faster node expansion; a deadlock fixed & 0.384 \\
5 & lead & speed-up & Faster dominance checks; pooled solutions; open-addressing table & 0.602 \\
6 & scout & search control & End game re-optimizes the tail of the best plan & 0.469 \\
7 & scout & speed-up & Children built lazily when they are taken from the queue & 0.568 \\
8 & scout & search control & Level-synchronous (beam) selection inside the iterations & 10.73 \\
9 & lead & speed-up & Position index per item class for the insertion dominance & 0.325 \\
10 & lead & candidate ranking & Children that the beam would reject are skipped by a bound & 1.25 \\
11 & scout & candidate ranking & Children blocked by a defect compete for the slots of their level & 3.74 \\
12 & scout & candidate ranking & Guide term that reserves diversity of stacks & 1.91 \\
\end{longtable}}

{\footnotesize\setlength{\tabcolsep}{5pt}\renewcommand{\arraystretch}{1.12}
\begin{longtable}{@{}rllp{0.60\textwidth}r@{}}
\caption{Accepted modifications: Last-mile routing (host: Cook et al.; 6 modifications)}\label{tab:mods:8}\\
\hline
No. & From & Class & Modification & Gain (\%) \\
\hline
\endfirsthead
\hline
No. & From & Class & Modification & Gain (\%) \\
\hline
\endhead
\hline
\endfoot
1 & scout & learned model & Transition cost between zones learned from the historical routes & 1.87 \\
2 & scout & learned model & Precedences between zones from the consensus of the historical routes & 0.232 \\
3 & scout & learned model & Symmetric travel times (minimum of the two directions) & 3.23 \\
4 & lead & learned model & Transition counts projected on the zones of the route & 0.361 \\
5 & scout & learned model & Prior from the zone codes with a fixed total mass & 0.917 \\
6 & lead & learned model & Cross-station prior on the rank of the first zone & 0.938 \\
\end{longtable}}

{\scriptsize\setlength{\tabcolsep}{5pt}\renewcommand{\arraystretch}{1.12}
\begin{longtable}{@{}lrrr|lrrr|lrrr@{}}
\caption{Results per instance: Vehicle routing, X set (100 instances; total distance)}\label{tab:inst:1}\\
\hline
Instance & Host & \sys{} & Impr.\ (\%) & Instance & Host & \sys{} & Impr.\ (\%) & Instance & Host & \sys{} & Impr.\ (\%) \\
\hline
\endfirsthead
\hline
Instance & Host & \sys{} & Impr.\ (\%) & Instance & Host & \sys{} & Impr.\ (\%) & Instance & Host & \sys{} & Impr.\ (\%) \\
\hline
\endhead
\hline
\endfoot
X-n101-k25 & 27591.0 & 27591.0 & +0.000 & X-n106-k14 & 26388.0 & 26362.0 & +0.099 & X-n110-k13 & 14971.0 & 14971.0 & +0.000 \\
X-n115-k10 & 12747.0 & 12747.0 & +0.000 & X-n120-k6 & 13332.0 & 13332.0 & +0.000 & X-n125-k30 & 55539.0 & 55539.0 & +0.000 \\
X-n129-k18 & 28940.0 & 28940.0 & +0.000 & X-n134-k13 & 10916.0 & 10916.0 & +0.000 & X-n139-k10 & 13590.0 & 13590.0 & +0.000 \\
X-n143-k7 & 15700.0 & 15700.0 & +0.000 & X-n148-k46 & 43448.0 & 43448.0 & +0.000 & X-n153-k22 & 21225.0 & 21223.3 & +0.008 \\
X-n157-k13 & 16876.0 & 16876.0 & +0.000 & X-n162-k11 & 14138.0 & 14138.0 & +0.000 & X-n167-k10 & 20557.0 & 20557.0 & +0.000 \\
X-n172-k51 & 45607.0 & 45607.0 & +0.000 & X-n176-k26 & 47812.0 & 47812.0 & +0.000 & X-n181-k23 & 25569.7 & 25569.0 & +0.003 \\
X-n186-k15 & 24145.0 & 24145.0 & +0.000 & X-n190-k8 & 17008.7 & 16980.0 & +0.169 & X-n195-k51 & 44241.7 & 44225.0 & +0.038 \\
X-n200-k36 & 58590.0 & 58585.0 & +0.009 & X-n204-k19 & 19565.0 & 19565.0 & +0.000 & X-n209-k16 & 30656.0 & 30656.0 & +0.000 \\
\end{longtable}}

{\scriptsize\setlength{\tabcolsep}{4pt}\renewcommand{\arraystretch}{1.12}
\begin{longtable}{@{}lrrrrrr|lrrrrrr@{}}
\caption{Results per instance: Job-shop scheduling, first set, instances used in the host paper (50 instances; makespan)}\label{tab:inst:2}\\
\hline
 & \multicolumn{3}{c}{300 s} & \multicolumn{3}{c|}{1 h} &  & \multicolumn{3}{c}{300 s} & \multicolumn{3}{c}{1 h} \\
Instance & Host & \sys{} & Impr.\ (\%) & Host & \sys{} & Impr.\ (\%) & Instance & Host & \sys{} & Impr.\ (\%) & Host & \sys{} & Impr.\ (\%) \\
\hline
\endfirsthead
\hline
 & \multicolumn{3}{c}{300 s} & \multicolumn{3}{c|}{1 h} &  & \multicolumn{3}{c}{300 s} & \multicolumn{3}{c}{1 h} \\
Instance & Host & \sys{} & Impr.\ (\%) & Host & \sys{} & Impr.\ (\%) & Instance & Host & \sys{} & Impr.\ (\%) & Host & \sys{} & Impr.\ (\%) \\
\hline
\endhead
\hline
\endfoot
ta01 & 1231.0 & 1231.0 & +0.000 & 1231.0 & 1231.0 & +0.000 & ta02 & 1244.0 & 1244.0 & +0.000 & 1244.0 & 1244.0 & +0.000 \\
ta03 & 1218.0 & 1218.0 & +0.000 & 1218.0 & 1218.0 & +0.000 & ta04 & 1175.0 & 1175.0 & +0.000 & 1175.0 & 1175.0 & +0.000 \\
ta05 & 1224.0 & 1224.0 & +0.000 & 1224.0 & 1224.0 & +0.000 & ta06 & 1238.3 & 1238.0 & +0.027 & 1238.0 & 1238.0 & +0.000 \\
ta07 & 1228.0 & 1228.0 & +0.000 & 1228.0 & 1228.0 & +0.000 & ta08 & 1217.0 & 1217.0 & +0.000 & 1217.0 & 1217.0 & +0.000 \\
ta09 & 1274.0 & 1274.0 & +0.000 & 1274.0 & 1274.0 & +0.000 & ta10 & 1243.0 & 1241.0 & +0.161 & 1242.3 & 1241.0 & +0.107 \\
ta11 & 1361.3 & 1359.0 & +0.171 & 1360.0 & 1358.0 & +0.147 & ta12 & 1373.0 & 1367.0 & +0.437 & 1371.7 & 1367.0 & +0.340 \\
ta13 & 1350.0 & 1346.7 & +0.247 & 1347.7 & 1343.7 & +0.297 & ta14 & 1345.0 & 1345.0 & +0.000 & 1345.0 & 1345.0 & +0.000 \\
ta15 & 1343.3 & 1339.0 & +0.323 & 1341.0 & 1339.0 & +0.149 & ta16 & 1363.3 & 1360.0 & +0.244 & 1360.3 & 1360.0 & +0.025 \\
\end{longtable}}

{\scriptsize\setlength{\tabcolsep}{5pt}\renewcommand{\arraystretch}{1.12}
\begin{longtable}{@{}lrrr|lrrr|lrrr@{}}
\caption{Results per instance: Job-shop scheduling, first set, remaining instances (30 instances; makespan)}\label{tab:inst:3}\\
\hline
Instance & Host & \sys{} & Impr.\ (\%) & Instance & Host & \sys{} & Impr.\ (\%) & Instance & Host & \sys{} & Impr.\ (\%) \\
\hline
\endfirsthead
\hline
Instance & Host & \sys{} & Impr.\ (\%) & Instance & Host & \sys{} & Impr.\ (\%) & Instance & Host & \sys{} & Impr.\ (\%) \\
\hline
\endhead
\hline
\endfoot
ta51 & 2760.0 & 2760.0 & +0.000 & ta52 & 2756.0 & 2756.0 & +0.000 & ta53 & 2717.0 & 2717.0 & +0.000 \\
ta54 & 2839.0 & 2839.0 & +0.000 & ta55 & 2679.0 & 2679.0 & +0.000 & ta56 & 2781.0 & 2781.0 & +0.000 \\
ta57 & 2943.0 & 2943.0 & +0.000 & ta58 & 2885.0 & 2885.0 & +0.000 & ta59 & 2655.0 & 2655.0 & +0.000 \\
ta60 & 2723.0 & 2723.0 & +0.000 & ta61 & 2868.0 & 2868.0 & +0.000 & ta62 & 2871.7 & 2869.0 & +0.093 \\
ta63 & 2755.0 & 2755.0 & +0.000 & ta64 & 2702.0 & 2702.0 & +0.000 & ta65 & 2725.0 & 2725.0 & +0.000 \\
ta66 & 2845.0 & 2845.0 & +0.000 & ta67 & 2825.0 & 2825.0 & +0.000 & ta68 & 2784.0 & 2784.0 & +0.000 \\
ta69 & 3071.0 & 3071.0 & +0.000 & ta70 & 2995.0 & 2995.0 & +0.000 & ta71 & 5464.0 & 5464.0 & +0.000 \\
ta72 & 5181.0 & 5181.0 & +0.000 & ta73 & 5568.0 & 5568.0 & +0.000 & ta74 & 5339.0 & 5339.0 & +0.000 \\
ta75 & 5392.0 & 5392.0 & +0.000 & ta76 & 5342.0 & 5342.0 & +0.000 & ta77 & 5436.0 & 5436.0 & +0.000 \\
ta78 & 5394.0 & 5394.0 & +0.000 & ta79 & 5358.0 & 5358.0 & +0.000 & ta80 & 5183.0 & 5183.0 & +0.000 \\
\end{longtable}}

{\scriptsize\setlength{\tabcolsep}{4pt}\renewcommand{\arraystretch}{1.12}
\begin{longtable}{@{}lrrrrrr|lrrrrrr@{}}
\caption{Results per instance: Job-shop scheduling, second set (80 instances; makespan)}\label{tab:inst:4}\\
\hline
 & \multicolumn{3}{c}{300 s} & \multicolumn{3}{c|}{1--5 h} &  & \multicolumn{3}{c}{300 s} & \multicolumn{3}{c}{1--5 h} \\
Instance & Host & \sys{} & Impr.\ (\%) & Host & \sys{} & Impr.\ (\%) & Instance & Host & \sys{} & Impr.\ (\%) & Host & \sys{} & Impr.\ (\%) \\
\hline
\endfirsthead
\hline
 & \multicolumn{3}{c}{300 s} & \multicolumn{3}{c|}{1--5 h} &  & \multicolumn{3}{c}{300 s} & \multicolumn{3}{c}{1--5 h} \\
Instance & Host & \sys{} & Impr.\ (\%) & Host & \sys{} & Impr.\ (\%) & Instance & Host & \sys{} & Impr.\ (\%) & Host & \sys{} & Impr.\ (\%) \\
\hline
\endhead
\hline
\endfoot
dmu01 & 2568.3 & 2564.0 & +0.17 & 2564.7 & 2563.0 & +0.06 & dmu02 & 2707.7 & 2706.0 & +0.06 & 2706.0 & 2706.0 & +0.00 \\
dmu03 & 2736.3 & 2738.7 & -0.09 & 2735.0 & 2731.0 & +0.15 & dmu04 & 2672.0 & 2669.0 & +0.11 & 2671.0 & 2669.0 & +0.07 \\
dmu05 & 2764.0 & 2756.7 & +0.27 & 2757.0 & 2757.0 & +0.00 & dmu06 & 3254.0 & 3248.3 & +0.17 & 3249.7 & 3244.7 & +0.15 \\
dmu07 & 3066.3 & 3046.0 & +0.66 & 3048.0 & 3046.0 & +0.07 & dmu08 & 3199.0 & 3193.0 & +0.19 & 3192.7 & 3188.0 & +0.15 \\
dmu09 & 3095.0 & 3094.0 & +0.03 & 3094.3 & 3092.7 & +0.05 & dmu10 & 2992.3 & 2990.0 & +0.08 & 2988.7 & 2986.0 & +0.09 \\
dmu11 & 3459.7 & 3442.0 & +0.51 & 3446.0 & 3440.0 & +0.17 & dmu12 & 3524.7 & 3508.0 & +0.47 & 3513.7 & 3504.0 & +0.28 \\
dmu13 & 3692.0 & 3681.0 & +0.30 & 3683.3 & 3681.0 & +0.06 & dmu14 & 3394.0 & 3394.0 & +0.00 & 3394.0 & 3394.0 & +0.00 \\
dmu15 & 3343.0 & 3343.0 & +0.00 & 3343.0 & 3343.0 & +0.00 & dmu16 & 3773.0 & 3762.3 & +0.28 & 3764.3 & 3755.0 & +0.25 \\
\end{longtable}}

{\scriptsize\setlength{\tabcolsep}{5pt}\renewcommand{\arraystretch}{1.12}
\begin{longtable}{@{}lrrr|lrrr|lrrr@{}}
\caption{Results per instance: Bin packing, suite 1 (500 instances; total area of the bins used)}\label{tab:inst:5}\\
\hline
Instance & Host & \sys{} & Impr.\ (\%) & Instance & Host & \sys{} & Impr.\ (\%) & Instance & Host & \sys{} & Impr.\ (\%) \\
\hline
\endfirsthead
\hline
Instance & Host & \sys{} & Impr.\ (\%) & Instance & Host & \sys{} & Impr.\ (\%) & Instance & Host & \sys{} & Impr.\ (\%) \\
\hline
\endhead
\hline
\endfoot
1 & 800.0 & 800.0 & +0.00 & 2 & 500.0 & 500.0 & +0.00 & 3 & 900.0 & 900.0 & +0.00 \\
4 & 600.0 & 600.0 & +0.00 & 5 & 600.0 & 600.0 & +0.00 & 6 & 900.0 & 900.0 & +0.00 \\
7 & 600.0 & 600.0 & +0.00 & 8 & 600.0 & 600.0 & +0.00 & 9 & 800.0 & 800.0 & +0.00 \\
10 & 800.0 & 800.0 & +0.00 & 11 & 1000.0 & 1000.0 & +0.00 & 12 & 1200.0 & 1200.0 & +0.00 \\
13 & 1700.0 & 1700.0 & +0.00 & 14 & 1400.0 & 1400.0 & +0.00 & 15 & 1500.0 & 1500.0 & +0.00 \\
16 & 1400.0 & 1400.0 & +0.00 & 17 & 1100.0 & 1100.0 & +0.00 & 18 & 1900.0 & 1900.0 & +0.00 \\
19 & 1100.0 & 1100.0 & +0.00 & 20 & 1100.0 & 1100.0 & +0.00 & 21 & 2300.0 & 2300.0 & +0.00 \\
22 & 1900.0 & 1900.0 & +0.00 & 23 & 2100.0 & 2100.0 & +0.00 & 24 & 2200.0 & 2200.0 & +0.00 \\
\end{longtable}}

{\scriptsize\setlength{\tabcolsep}{5pt}\renewcommand{\arraystretch}{1.12}
\begin{longtable}{@{}lrrr|lrrr|lrrr@{}}
\caption{Results per instance: Bin packing, suite 2 (500 instances; total area of the bins used)}\label{tab:inst:6}\\
\hline
Instance & Host & \sys{} & Impr.\ (\%) & Instance & Host & \sys{} & Impr.\ (\%) & Instance & Host & \sys{} & Impr.\ (\%) \\
\hline
\endfirsthead
\hline
Instance & Host & \sys{} & Impr.\ (\%) & Instance & Host & \sys{} & Impr.\ (\%) & Instance & Host & \sys{} & Impr.\ (\%) \\
\hline
\endhead
\hline
\endfoot
1 & 727.0 & 727.0 & +0.00 & 2 & 462.0 & 462.0 & +0.00 & 3 & 764.0 & 764.0 & +0.00 \\
4 & 488.0 & 488.0 & +0.00 & 5 & 575.0 & 575.0 & +0.00 & 6 & 806.0 & 806.0 & +0.00 \\
7 & 572.0 & 572.0 & +0.00 & 8 & 552.0 & 552.0 & +0.00 & 9 & 726.0 & 726.0 & +0.00 \\
10 & 740.0 & 740.0 & +0.00 & 11 & 915.3 & 908.0 & +0.80 & 12 & 1125.0 & 1125.0 & +0.00 \\
13 & 1424.0 & 1422.0 & +0.14 & 14 & 1334.7 & 1332.0 & +0.20 & 15 & 1421.0 & 1421.0 & +0.00 \\
16 & 1091.0 & 1091.0 & +0.00 & 17 & 1088.0 & 1088.0 & +0.00 & 18 & 1711.0 & 1711.0 & +0.00 \\
19 & 1044.0 & 1044.0 & +0.00 & 20 & 1060.0 & 1060.0 & +0.00 & 21 & 2057.0 & 2050.0 & +0.34 \\
22 & 1817.0 & 1817.0 & +0.00 & 23 & 1908.0 & 1904.0 & +0.21 & 24 & 1992.0 & 1992.0 & +0.00 \\
\end{longtable}}

{\scriptsize\setlength{\tabcolsep}{5pt}\renewcommand{\arraystretch}{1.12}
\begin{longtable}{@{}lrrr|lrrr|lrrr@{}}
\caption{Results per instance: Bin packing, suites 3 and 4 (355 instances; total area of the bins used)}\label{tab:inst:7}\\
\hline
Instance & Host & \sys{} & Impr.\ (\%) & Instance & Host & \sys{} & Impr.\ (\%) & Instance & Host & \sys{} & Impr.\ (\%) \\
\hline
\endfirsthead
\hline
Instance & Host & \sys{} & Impr.\ (\%) & Instance & Host & \sys{} & Impr.\ (\%) & Instance & Host & \sys{} & Impr.\ (\%) \\
\hline
\endhead
\hline
\endfoot
HT-1 & 2600.0 & 2600.0 & +0.00 & HT-2 & 2600.0 & 2600.0 & +0.00 & HT-3 & 2600.0 & 2600.0 & +0.00 \\
HT-4 & 2900.0 & 2900.0 & +0.00 & HT-5 & 2700.0 & 2700.0 & +0.00 & HT-6 & 25700.0 & 25500.0 & +0.78 \\
HT-7 & 26400.0 & 26400.0 & +0.00 & HT-8 & 26200.0 & 26100.0 & +0.38 & HT-9 & 25800.0 & 25800.0 & +0.00 \\
HT-10 & 25500.0 & 25500.0 & +0.00 & HT-11 & 40800.0 & 40800.0 & +0.00 & HT-12 & 41400.0 & 41400.0 & +0.00 \\
HT-13 & 40800.0 & 40800.0 & +0.00 & HT-14 & 40800.0 & 40800.0 & +0.00 & HT-15 & 40200.0 & 40200.0 & +0.00 \\
ONV-1 & 1100000 & 1000000 & +9.09 & ONV-2 & 1000000 & 1000000 & +0.00 & ONV-3 & 1131667 & 1000000 & +11.63 \\
ONV-4 & 1151667 & 1000000 & +13.17 & ONV-5 & 1000000 & 1000000 & +0.00 & ONV-6 & 1057611 & 1000000 & +5.45 \\
ONV-7 & 1000000 & 1000000 & +0.00 & ONV-8 & 1000000 & 1000000 & +0.00 & ONV-9 & 1000000 & 1000000 & +0.00 \\
\end{longtable}}

{\scriptsize\setlength{\tabcolsep}{5pt}\renewcommand{\arraystretch}{1.12}
\begin{longtable}{@{}lrrr|lrrr@{}}
\caption{Results per instance: Weighted vertex coloring, hard instances (48 instances; coloring cost)}\label{tab:inst:8}\\
\hline
Instance & Host & \sys{} & Impr.\ (\%) & Instance & Host & \sys{} & Impr.\ (\%) \\
\hline
\endfirsthead
\hline
Instance & Host & \sys{} & Impr.\ (\%) & Instance & Host & \sys{} & Impr.\ (\%) \\
\hline
\endhead
\hline
\endfoot
C2000.5 & 2304.0 & 2197.0 & +4.64 & C2000.9 & 6031.3 & 5606.3 & +7.05 \\
DSJC125.5g & 71.00 & 71.00 & +0.00 & DSJC125.5gb & 242.3 & 241.3 & +0.41 \\
DSJC125.9g & 169.0 & 169.0 & +0.00 & DSJC125.9gb & 604.0 & 604.0 & +0.00 \\
DSJC250.1 & 128.3 & 127.7 & +0.52 & DSJC250.5 & 400.0 & 396.0 & +1.00 \\
DSJC250.9 & 936.3 & 935.0 & +0.14 & DSJC500.1 & 188.7 & 185.0 & +1.94 \\
DSJC500.5 & 720.3 & 706.3 & +1.94 & DSJC500.9 & 1690.7 & 1676.0 & +0.87 \\
DSJC1000.1 & 307.7 & 300.0 & +2.49 & DSJC1000.5 & 1238.3 & 1213.0 & +2.05 \\
DSJC1000.9 & 2959.3 & 2886.7 & +2.46 & flat1000\_50\_0 & 1198.3 & 1170.7 & +2.31 \\
\end{longtable}}

{\scriptsize\setlength{\tabcolsep}{5pt}\renewcommand{\arraystretch}{1.12}
\begin{longtable}{@{}lrrr|lrrr@{}}
\caption{Results per instance: Maximum-weight independent set, small graphs (19 instances; weight (maximized))}\label{tab:inst:9}\\
\hline
Instance & Host & \sys{} & Impr.\ (\%) & Instance & Host & \sys{} & Impr.\ (\%) \\
\hline
\endfirsthead
\hline
Instance & Host & \sys{} & Impr.\ (\%) & Instance & Host & \sys{} & Impr.\ (\%) \\
\hline
\endhead
\hline
\endfoot
MR-D-01 & 1690980249 & 1691665059 & +0.040 & MR-D-03 & 1757213605 & 1758564656 & +0.077 \\
MR-D-05 & 1787475263 & 1789331735 & +0.104 & MR-D-FN & 1797701066 & 1799983600 & +0.127 \\
MR-W-FN & 5386495180 & 5386842781 & +0.006 & MT-D-01 & 238166485 & 238166485 & +0.000 \\
MT-D-200 & 287095263 & 287065779 & -0.010 & MT-D-FN & 290866943 & 290866943 & +0.000 \\
MT-W-01 & 312121568 & 312121568 & +0.000 & MT-W-200 & 384053442 & 384054727 & +0.000 \\
MT-W-FN & 390864504 & 390869891 & +0.001 & MW-D-01 & 476284284 & 476369702 & +0.018 \\
MW-D-20 & 524791159 & 525854892 & +0.203 & MW-D-40 & 535921697 & 537173114 & +0.234 \\
MW-D-FN & 542304912 & 543714428 & +0.260 & MW-W-01 & 1270305952 & 1270305952 & +0.000 \\
MW-W-05 & 1328415516 & 1327908258 & -0.038 & MW-W-10 & 1341877232 & 1342707505 & +0.062 \\
MW-W-FN & 1347974214 & 1350264940 & +0.170 & & & \\
\end{longtable}}

{\scriptsize\setlength{\tabcolsep}{5pt}\renewcommand{\arraystretch}{1.12}
\begin{longtable}{@{}lrrr|lrrr|lrrr@{}}
\caption{Results per instance: Maximum-weight independent set, large graphs (19 instances; weight (maximized))}\label{tab:inst:10}\\
\hline
Instance & Host & \sys{} & Impr.\ (\%) & Instance & Host & \sys{} & Impr.\ (\%) & Instance & Host & \sys{} & Impr.\ (\%) \\
\hline
\endfirsthead
\hline
Instance & Host & \sys{} & Impr.\ (\%) & Instance & Host & \sys{} & Impr.\ (\%) & Instance & Host & \sys{} & Impr.\ (\%) \\
\hline
\endhead
\hline
\endfoot
CR-S-L-1 & 5682593 & 5689124 & +0.115 & CR-S-L-2 & 5772614 & 5786962 & +0.249 & CR-S-L-4 & 5770704 & 5776588 & +0.102 \\
CR-S-L-6 & 3931345 & 3934003 & +0.068 & CR-S-L-7 & 2016833 & 2018241 & +0.070 & CR-T-C-1 & 4736981 & 4738804 & +0.038 \\
CR-T-C-2 & 4962687 & 4964610 & +0.039 & CR-T-D-4 & 4904149 & 4910244 & +0.124 & CR-T-D-6 & 3019415 & 3023020 & +0.119 \\
CR-T-D-7 & 1458954 & 1459234 & +0.019 & CW-S-L-1 & 1656675 & 1658483 & +0.109 & CW-S-L-2 & 1732175 & 1735960 & +0.218 \\
CW-S-L-4 & 1748520 & 1752505 & +0.228 & CW-S-L-6 & 1174265 & 1174785 & +0.044 & CW-S-L-7 & 593237 & 593623 & +0.065 \\
CW-T-C-1 & 1333904 & 1336011 & +0.158 & CW-T-C-2 & 944126 & 944509 & +0.041 & CW-T-D-4 & 460558 & 460920 & +0.079 \\
CW-T-D-6 & 460799 & 461113 & +0.068 & & & & & & & \\
\end{longtable}}

{\scriptsize\setlength{\tabcolsep}{5pt}\renewcommand{\arraystretch}{1.12}
\begin{longtable}{@{}lrrr|lrrr@{}}
\caption{Results per instance: Critical node detection (42 instances; pairwise connectivity)}\label{tab:inst:11}\\
\hline
Instance & Host & \sys{} & Impr.\ (\%) & Instance & Host & \sys{} & Impr.\ (\%) \\
\hline
\endfirsthead
\hline
Instance & Host & \sys{} & Impr.\ (\%) & Instance & Host & \sys{} & Impr.\ (\%) \\
\hline
\endhead
\hline
\endfoot
astroph & 63432426 & 45812588 & +27.78 & BarabasiAlbert\_n500m1 & 195.0 & 195.0 & +0.00 \\
BarabasiAlbert\_n1000m1 & 558.0 & 558.0 & +0.00 & BarabasiAlbert\_n2500m1 & 3704.0 & 3704.0 & +0.00 \\
BarabasiAlbert\_n5000m1 & 10196.0 & 10196.0 & +0.00 & Bovine & 268.0 & 268.0 & +0.00 \\
Circuit & 2099.0 & 2099.0 & +0.00 & condmat & 10516000 & 1563377 & +85.13 \\
Ecoli & 806.0 & 806.0 & +0.00 & ErdosRenyi\_n235 & 295.0 & 295.0 & +0.00 \\
ErdosRenyi\_n466 & 1524.0 & 1524.0 & +0.00 & ErdosRenyi\_n941 & 5033.0 & 5029.7 & +0.07 \\
ErdosRenyi\_n2344 & 977310 & 931843 & +4.65 & EU\_flights & 348545 & 348268 & +0.08 \\
facebook & 753588 & 368628 & +51.08 & ForestFire\_n250 & 194.0 & 194.0 & +0.00 \\
\end{longtable}}

{\scriptsize\setlength{\tabcolsep}{5pt}\renewcommand{\arraystretch}{1.12}
\begin{longtable}{@{}lrrr|lrrr|lrrr@{}}
\caption{Results per instance: Glass cutting (50 instances; waste)}\label{tab:inst:12}\\
\hline
Instance & Host & \sys{} & Impr.\ (\%) & Instance & Host & \sys{} & Impr.\ (\%) & Instance & Host & \sys{} & Impr.\ (\%) \\
\hline
\endfirsthead
\hline
Instance & Host & \sys{} & Impr.\ (\%) & Instance & Host & \sys{} & Impr.\ (\%) & Instance & Host & \sys{} & Impr.\ (\%) \\
\hline
\endhead
\hline
\endfoot
A1 & 425486 & 425486 & +0.00 & A2 & 7063859 & 4669199 & +33.90 & A3 & 3024240 & 2777070 & +8.17 \\
A4 & 3534630 & 3088440 & +12.62 & A5 & 3566133 & 3033273 & +14.94 & A6 & 3389640 & 3476310 & -2.56 \\
A7 & 4584990 & 4353870 & +5.04 & A8 & 9971114 & 8491304 & +14.84 & A9 & 2664276 & 2673906 & -0.36 \\
A10 & 4524151 & 4215991 & +6.81 & A11 & 4827589 & 4487329 & +7.05 & A12 & 2082184 & 2217004 & -6.47 \\
A13 & 10477263 & 8682873 & +17.13 & A14 & 12386418 & 10524618 & +15.03 & A15 & 13185041 & 10633091 & +19.35 \\
A16 & 3380333 & 3380333 & +0.00 & A17 & 3617251 & 3617251 & +0.00 & A18 & 5352768 & 4957938 & +7.38 \\
A19 & 3708944 & 3323744 & +10.39 & A20 & 1467925 & 1467925 & +0.00 & B1 & 3765558 & 3020838 & +19.78 \\
B2 & 15481355 & 13398065 & +13.46 & B3 & 19841033 & 17048333 & +14.08 & B4 & 8965615 & 7029985 & +21.59 \\
\end{longtable}}

{\scriptsize\setlength{\tabcolsep}{5pt}\renewcommand{\arraystretch}{1.12}
\begin{longtable}{@{}lrrr|lrrr|lrrr@{}}
\caption{Results per instance: Last-mile routing, evaluation batches (155 instances; official score of the batch)}\label{tab:inst:13}\\
\hline
Instance & Host & \sys{} & Impr.\ (\%) & Instance & Host & \sys{} & Impr.\ (\%) & Instance & Host & \sys{} & Impr.\ (\%) \\
\hline
\endfirsthead
\hline
Instance & Host & \sys{} & Impr.\ (\%) & Instance & Host & \sys{} & Impr.\ (\%) & Instance & Host & \sys{} & Impr.\ (\%) \\
\hline
\endhead
\hline
\endfoot
P001 & 0.03694 & 0.04033 & -9.18 & P002 & 0.01890 & 0.01946 & -2.97 & P003 & 0.03313 & 0.02906 & +12.27 \\
P004 & 0.03420 & 0.03380 & +1.18 & P005 & 0.04016 & 0.03980 & +0.92 & P006 & 0.02301 & 0.02102 & +8.66 \\
P007 & 0.04360 & 0.04435 & -1.73 & P008 & 0.05766 & 0.06021 & -4.41 & P009 & 0.03976 & 0.04471 & -12.45 \\
P010 & 0.03074 & 0.03025 & +1.62 & P011 & 0.02893 & 0.02908 & -0.54 & P012 & 0.04546 & 0.04498 & +1.06 \\
P013 & 0.03624 & 0.03571 & +1.44 & P014 & 0.02600 & 0.02662 & -2.37 & P015 & 0.02827 & 0.02979 & -5.37 \\
P016 & 0.02773 & 0.02823 & -1.77 & P017 & 0.02668 & 0.02638 & +1.13 & P018 & 0.00988 & 0.00866 & +12.40 \\
P019 & 0.00526 & 0.00498 & +5.29 & P020 & 0.01105 & 0.01030 & +6.72 & P021 & 0.00590 & 0.00777 & -31.75 \\
P022 & 0.01393 & 0.01259 & +9.60 & P023 & 0.01270 & 0.01150 & +9.49 & P024 & 0.00937 & 0.00887 & +5.40 \\
\end{longtable}}

\section{Code Availability}\label{supp:code}
The framework and the eight enhanced solvers are available in the following repositories. The main repository contains the framework and links to the solver repositories; each solver repository contains the final source code of one enhanced solver and its build instructions.
\begin{center}
\footnotesize
\begin{tabular}{@{}ll@{}}
\hline
Problem & Repository \\
\hline
Framework (main repository) & \url{https://github.com/ZHANG-NI/EpicCO} \\
Capacitated vehicle routing & \url{https://github.com/ZHANG-NI/EpicCO-CVRP} \\
Job-shop scheduling & \url{https://github.com/ZHANG-NI/EpicCO-JSSP} \\
Two-dimensional guillotine bin packing & \url{https://github.com/ZHANG-NI/EpicCO-BinPacking} \\
Weighted vertex coloring & \url{https://github.com/ZHANG-NI/EpicCO-VertexColoring} \\
Maximum-weight independent set & \url{https://github.com/ZHANG-NI/EpicCO-IndependentSet} \\
Critical node detection & \url{https://github.com/ZHANG-NI/EpicCO-CriticalNodes} \\
Glass cutting & \url{https://github.com/ZHANG-NI/EpicCO-GlassCutting} \\
Last-mile routing & \url{https://github.com/ZHANG-NI/EpicCO-LastMileRouting} \\
\hline
\end{tabular}
\end{center}

\end{document}